\RequirePackage{fix-cm}
\documentclass[nonblindrev]{informs4TD}
\makeatletter
\renewcommand\AAnormalsizeXI{\@setfontsize\normalsizeXI{11}{12.66}\Dskips{1.0}{0.3}{0.5}{0.6}\let\@listi\@listI\baselineskip19.7pt plus 1pt\@bls=19.7pt\@em=11pt\relax}
\makeatother
\OneAndAHalfSpacedXI
\usepackage{lmodern}
\makeatletter\input{ot1lmss.fd}\makeatother
\DeclareFontShape{OT1}{lmss}{m}{sc}{<->ssub*lmr/m/sc}{}
\usepackage{microtype}

\usepackage{graphicx}
\usepackage{amsmath,amssymb}
\usepackage{booktabs}
\usepackage{tabularx}
\usepackage{multirow}
\usepackage{float}
\usepackage{placeins}
\usepackage{xcolor}
\usepackage{xurl}

\usepackage[sort]{natbib}
 \bibpunct[, ]{(}{)}{,}{a}{}{,}%
 \def\bibfont{\fontsize{10}{19.7}\selectfont}%
\setcitestyle{citesep={;}}

\TheoremsNumberedThrough
\EquationsNumberedThrough
\providecommand{\RRHFirstLine}[1]{}
\providecommand{\LRHFirstLine}[1]{}
\makeatletter\@ifundefined{assumption}{\newtheorem{assumption}{Assumption}}{}\makeatother

\definecolor{chicago-maroon}{RGB}{128,0,0}

\usepackage[colorlinks,citecolor=chicago-maroon,urlcolor=chicago-maroon,linkcolor=chicago-maroon]{hyperref}
\usepackage[nameinlink]{cleveref}
\crefname{assumption}{Assumption}{Assumptions}
\crefname{lemma}{Lemma}{Lemmas}
\crefname{theorem}{Theorem}{Theorems}
\crefname{corollary}{Corollary}{Corollaries}
\crefname{proposition}{Proposition}{Propositions}
\crefname{claim}{Claim}{Claims}
\crefname{example}{Example}{Examples}
\crefname{remark}{Remark}{Remarks}
\crefname{definition}{Definition}{Definitions}
\crefname{figure}{Figure}{Figures}
\crefname{section}{Section}{Sections}
\crefname{subsection}{Section}{Sections}
\crefname{subsubsection}{Section}{Sections}
\crefname{appendix}{Appendix}{Appendices}
\crefname{table}{Table}{Tables}
\crefformat{equation}{(#2#1#3)}
\Crefformat{equation}{(#2#1#3)}

\makeatletter
\renewcommand{\env@matrix}{%
  \hskip -\arraycolsep
  \let\@ifnextchar\new@ifnextchar
  \def\arraystretch{0.62}%
  \array{*{\c@MaxMatrixCols}{c}}%
}
\makeatother

\RUNAUTHOR{Dai and Swaminathan}
\RUNTITLE{Autonomy Levels of AI in Business Operations}

\TITLE{Autonomy Levels of AI in Business Operations}

\ARTICLEAUTHORS{
\AUTHOR{Tinglong Dai{$^\ast$}  \hspace{0.25in} Jayashankar M. Swaminathan{$^\dagger$}}
\smallskip \smallskip
\AFF{
{$^\ast$}Carey Business School, Johns Hopkins University, Baltimore, Maryland 21202;
Data Science and AI Institute, Johns Hopkins University, Baltimore, Maryland 21218,
\href{mailto:dai@jhu.edu}{\tt dai@jhu.edu}\\
\smallskip
{$^\dagger$}Kenan-Flagler Business School, University of North Carolina at Chapel Hill, North Carolina 27599, \href{mailto:msj@unc.edu}{\tt msj@unc.edu}}
}

\ABSTRACT{%
\textit{Problem definition}: A differentiating feature of AI, compared with other information technologies, is that it forces clarity in decision rights: which operational decisions are retained by humans and which are delegated to an AI system. A retained decision is executed only after human approval; a delegated decision is executed and later checked by human verifiers. As more decisions are delegated to AI, this verification can become the scarce resource.
\textit{Methodology/results}: We model a firm that decides what share of decisions to delegate to AI in each of two linked tasks: task 1 proposes actions (e.g., plans and diagnoses), and task 2 commits resources to them (e.g., orders and treatments). We show that when the same verifiers handle both tasks, more valuable proposals lead the firm to delegate more of task~1. Checking the delegated decisions raises the verification load, so the firm requires approval for more commitments in task~2. When the firm learns by delegating task~1, this learning effect leads it to delegate more of that task, requiring approval for more commitments. More readily verifiable proposals can produce a verification rebound, in which the firm's verification load increases.
\textit{Managerial implications}: Better AI in one task can call for less autonomy in a linked task. When tasks share verifiers, managers left siloed can grant AI more autonomy than the firm would. A firm should therefore set autonomy for the whole workflow or charge each manager for verifier capacity at its marginal cost. Delegation decisions should weigh how readily AI's output can be verified along with how valuable it is. We also propose six Operations Autonomy Levels, from AI that only reports (level~0) to AI that controls a whole domain (level~5); better AI in task~1 can move a workflow to a lower autonomy level.
}


\HISTORY{This version: December 9, 2026}

\begin{document}

{\hfuzz=3pt \maketitle\par}

\section{Introduction}
\label{sec:intro}

Firms now increasingly delegate operational decisions to AI systems. In one OpenAI team, coding agents write all the code and often merge their own changes, and the team reports that human quality-assurance capacity became its bottleneck \citep{OpenAI2026HarnessEngineering}. A 2026 study counts 932,791 code changes that five coding agents proposed to 116,211 GitHub projects by August 2025 \citep{LiZhangHassan2026AIDev}. Walmart has used a chatbot to negotiate prices and payment terms with its tail-end suppliers \citep{VanHoekEtAl2022Walmart}. AI makes such decisions at little cost, and \citet{CataliniHuiWu2026} argue that human capacity to check them becomes the scarce resource. A firm that deploys such AI must decide which AI decisions to \emph{delegate}, that is, to execute without human approval.

Earlier information technologies automated tasks whose rules could be specified in advance. By contrast, large language models and the AI agents built on them can perform tasks whose rules cannot be specified in advance, and they err differently. Some of their output is hallucinated \citep{DaiTaylor2025}, and in the workflows we study, a human verifier must catch and correct it. Their errors can be rare but costly. The verifier can catch an error at approval, which delays the decision, or after the decision is executed, when the error costs more to correct. An erroneous order already sent to a supplier, for example, must be traced and canceled if it still can be. We assume that a delegated decision requires more verifier capacity to check than the same decision would require to approve. A firm that designs a workflow must allocate \emph{decision rights} (which decisions are retained by humans and which are delegated to AI) and set \emph{guardrails} (controls fixed in advance, such as policy limits and override windows) around the delegated ones \citep{CohenEtAl2026OMForum}.

Consider a firm whose AI system drafts replenishment plans and turns each plan into purchase orders. The firm decides how many plans and how many orders to delegate, and one team of human verifiers checks every delegated plan and resolves the exceptions that delegated orders raise.

Motivated by such workflows, we develop a parsimonious model in which a firm decides what share of an AI system's decisions it delegates in two linked tasks: task~1 proposes actions, such as plans and diagnoses, and task~2 commits resources to them, such as orders and courses of treatment. Delegating a decision brings an operational benefit, such as faster execution, and saves approval cost, but it exposes the firm to AI errors and adds to the verifiers' workload. The model addresses three questions.

First, does better AI call for more autonomy? One would expect autonomy to follow capability: the better AI performs a task, the more authority it should receive in that task. This expectation holds when the tasks do not interact, as when each task has its own verifiers. We show that when the same verifiers check both tasks, better AI in task~1 can call for less autonomy in task~2: a better AI system for drafting replenishment plans, for example, can lead a firm to require approval for more of its purchase orders. Suppose better AI makes its decisions in task~1 \emph{more valuable}, that is, increases the operational benefit of delegating them. The firm delegates more of task~1, and the verifiers have more delegated decisions to check. Their workload increases, and with it the marginal cost of delegation in task~2. If better AI in task~1 adds little to the value of delegating task~2, the firm then requires approval for more decisions in task~2. If the workload is heavy enough, the firm delegates none of task~2, and every decision in that task is executed only after human approval.

Second, what if the firm can learn by delegating? Each delegated decision leaves a record of where the instructions given to AI need changes, and checking it trains the verifiers; we call the improvement that follows \emph{learning by delegating}. Working with AI can build or erode human skill: customer-support agents who had used a generative AI assistant kept part of its benefit during outages, when it offered no suggestions \citep{BrynjolfssonLiRaymond2023}, and endoscopists who had worked with AI detected fewer adenomas without it \citep{BudzynEtAl2025}. A forward-looking firm weighs next period's gains, and a myopic firm ignores them. With a single task, the forward-looking firm delegates at least as much now as a myopic firm whenever delegation improves AI and trains the verifiers faster than it erodes their skill. It may also delegate even when the current net benefit is negative. With shared verifiers, learning by delegating, akin to better AI in task~1, can call for less autonomy in task~2. Suppose the firm learns only from the decisions it delegates in task~1. A forward-looking firm can then delegate more of task~1 now and require approval for more decisions in task~2 than a myopic firm.

Third, how does autonomy in task~2 change when AI's decisions in task~1 become more valuable or \emph{more readily verifiable}, that is, when checking each of them requires less verifier capacity? Either improvement leads the firm to delegate more of task~1. If the decisions become more valuable, each requires the same verifier capacity as before, so the additional delegated decisions leave the verifiers less capacity for task~2. If the decisions become more readily verifiable, each requires less capacity, but the firm delegates more of them. When the share of task~1 the firm delegates is below a threshold we derive, making its decisions slightly more readily verifiable leads the firm to delegate so many more that the verifiers' workload increases and the firm delegates less of task~2. We call this a \emph{verification rebound}. A firm choosing an AI system should therefore weigh how readily its decisions can be verified along with how valuable they are.

We map the model to \emph{Operations Autonomy Levels} (OALs), a six-level scale that describes a workflow by how much of each task it delegates and by its guardrails, from AI that only reports (level~0) to AI that controls a whole domain (level~5). The model places each level in a region of authority in the two tasks and shows which parameters move a workflow between levels. Guardrails that make delegated decisions more readily verifiable, or that limit the losses from their errors, can move a workflow up the scale, and when the same verifiers check both tasks, better AI in task~1 can move a workflow down.

\cref{sec:literature} reviews the literature. \cref{sec:ai-decision-rights} sets up the model and a benchmark, \cref{sec:analysis} analyzes the static problem, and \cref{sec:dynamics} adds learning by delegating. \cref{subsec:OAL} applies the Operations Autonomy Levels to three operational domains and states testable predictions. \cref{sec:extensions} presents extensions, and \cref{sec:conclu} concludes. The Online Appendix contains the notation and all proofs.

\section{Literature}
\label{sec:literature}

Our paper contributes to three streams of literature: (1) the economics of delegation and decision authority, (2) the operations management literature on AI and digital technologies, including human--AI interaction, and (3) learning by doing and technology adoption.

First, the economics literature has examined when a principal should delegate a decision to an agent who knows more about it but whose objectives differ from the principal's. \citet{FamaJensen1983} divide a decision process into initiation, ratification, implementation, and monitoring. \citet[p.~1]{AghionTirole1997} distinguish formal authority, ``the right to decide,'' from real authority, ``the effective control over decisions,'' and \citet{Dessein2002} identifies when delegating a decision to a better-informed agent dominates communicating with it. \citet{AlonsoDesseinMatouschek2008} examine when coordination across interdependent units requires centralization, which trades coordination against adaptation to the private information of unit managers. In the economics of AI, \citet{AgrawalGansGoldfarb2019} separate prediction, which AI makes less expensive, from judgment, which humans exercise when an objective cannot be coded. \citet{AtheyBryanGans2020} show that a principal who needs a human agent to learn about payoffs is more likely to give that agent decision authority, even when an AI system's choices are better aligned. \citet{CataliniHuiWu2026} argue that as AI lowers the cost of execution, human capacity to verify its output becomes the binding constraint on growth, and \citet{IdeTalamas2025} add autonomous and non-autonomous AI to the knowledge hierarchies of \citet{Garicano2000}, in which problem solvers handle the exceptions that workers cannot resolve. Our paper relates to but departs from this literature in two ways. First, we model delegation to AI, whose costs are the losses from AI's errors and the verifier capacity needed to check its decisions. The authority a firm grants therefore depends on how AI performs and how readily its decisions can be verified, and the model shows how that authority should change as AI improves. Second, we study the scarcity of human verification within a workflow. The firm sets AI's autonomy in each of two linked tasks, and the same verifiers check both, so authority in one task changes the value of authority in the other, an interaction we analyze with the tools of \citet{MilgromRoberts1990,MilgromRoberts1995}. Whether a firm can leave autonomy to the manager of each task depends on this interaction.

Second, our paper relates to the operations management literature on AI and digital technologies \citep{CohenEtAl2026OMForum,DaiSwaminathan2025FoundationalFramework,OlsenTomlin2020Industry40,Swaminathan2025OMForum}. Empirical studies document how decision makers adjust or override algorithmic recommendations \citep{KesavanKushwaha2020,SunZhangHuVanMieghem2022}, and \citet{IbrahimKimTong2021} show how to elicit human judgment so that it improves algorithmic predictions. Field studies measure the effect of generative AI on worker productivity \citep{BrynjolfssonLiRaymond2023,DellAcquaEtAl2026}. \citet{BoyaciCanyakmazdeVericourt2024} model how machine input shapes decisions under cognitive limitations, \citet{ChengXieZhengLuoOoi2025} show that moderately accurate predictions of a patient's condition improve extubation decisions in intensive care even when physicians overtrust them, \citet{LuTomlin2025} characterize how much of an AI forecast to disclose to an operations manager, and \citet{DaiTaylor2025} examine the joint design of enterprise AI systems and worker incentives. Our paper differs from these studies by examining which decisions a firm should let AI make without human approval.

A related set of studies examines human effort and skill alongside AI. \citet{BastaniCachon2025} show that motivating human vigilance becomes costly as AI becomes more reliable, \citet{SideriusShumskyTaylor2026} study the atrophy of expertise under organizational AI usage, and \citet{CaosunAral2026} show that forward-looking reliance on AI can rationally erode skill. \citet{SinghGhoshDai2026} examine how much work a firm should leave to AI when delegating erodes, and keeping workers engaged builds, the skills the firm needs if AI fails. \citet{FugenerWalznerGupta2026} show how a firm with limited human resources should divide judgment tasks among automation, augmentation, and human work. Our analysis differs from this research in two ways. First, we study authority across linked tasks that share verifiers. This allows us to examine how better AI in one task changes the autonomy a firm should grant in another, with implications for firms that set each task's autonomy by AI's capability in that task alone. Second, the scarce human resource in our model is the checking of decisions that AI has already executed. We can therefore compare AI whose decisions are more valuable with AI whose decisions are more readily verifiable, which matters when a firm chooses an AI system.

Third, our dynamic analysis builds on the economics of learning by doing and technology adoption. \citet{Arrow1962} models productivity gains from cumulative experience, and \citet{Spence1981} shows that a forward-looking producer expands output beyond the myopic level because output lowers future cost. Our learning premium follows this logic: it compares the authority that a forward-looking firm and a myopic firm grant in a single task. \citet{PisanoBohmerEdmondson2001} show that organizations adopting the same technology differ widely in how fast they learn, and \citet{GurkanDeVericourt2022} examine how a firm should price and contract when usage data improve its AI product. \Citet{deVericourtGurkan2026} show that if a machine's correctness can be verified only when the decision maker acts, the decision maker may never learn whether the machine is better. \citet{YooHuangArifoglu2021} analyze the lean start-up method, in which the information a firm obtains about consumer preferences depends on the test product it builds. \citet{Rosenberg1976} argues expected improvements can lead a firm to postpone adoption, and \citet{BalcerLippman1984} characterize optimal adoption by a threshold policy. Our paper departs from this literature in two ways. First, the firm learns from the work it delegates, and this learning can be negative when delegation erodes the verifiers' skills \citep{Bainbridge1983,CaosunAral2026,SideriusShumskyTaylor2026}. As a result, we can identify when learning calls for more delegation than a myopic firm chooses and when it justifies a pilot of AI whose current net benefit is negative. Second, we study learning across tasks that share verifiers and distinguish experience that makes AI's decisions in a task more valuable from experience that makes them more readily verifiable. We can then trace how the kind of experience gained in one task shapes future authority in the other.

\section{AI and Decision Rights}
\label{sec:ai-decision-rights}

We begin with a single task in \cref{sec:single-task} and then extend the model to two linked tasks in \cref{subsubsec:two-stage}. \cref{sec:benchmark} presents a benchmark. \cref{tab:notation} in the Online Appendix summarizes the notation.

\subsection{Single-Task Model}
\label{sec:single-task}

Consider a firm that uses an AI system for a recurring operational decision, such as reordering a family of stock-keeping units. We normalize the number of decisions to one and let $a\in[0,1]$ denote the share that the firm delegates to AI. A delegated decision is executed without human approval, and a retained decision is executed only after approval. Thus, $a=0$ means full human control, and $a=1$ means full delegation. We assume that the firm delegates the most routine decisions first, on which AI errors cost almost nothing, and less routine decisions as $a$ increases.

Human verifiers check delegated decisions for errors and resolve the exceptions they raise; we call this work \emph{verification}. Some decisions are executed unless a human vetoes them in time, such as a reorder that is sent after 24 hours unless a verifier cancels it. Such a decision needs no approval, so it counts as delegated, and checking it before the deadline is part of verification.

The firm chooses $a$ to maximize
\begin{align}\label{eq:V-single}
V(a)=G(a)-m(a,\delta)-k(a,\kappa)-h(1-a),
\end{align}
where $G$ is the operational benefit of delegated decisions, $m$ is the misalignment loss from their errors, $k$ is the cost of verifying them, and $h$ is the approval cost of retained decisions. For tractability, we consider the following representations:
\begin{align*}
G(a)=\alpha a-\frac{\gamma}{2}\,a^2,\qquad
m(a,\delta)=\delta a^2,\qquad
k(a,\kappa)=\kappa a,\qquad
h(1-a)=\eta\,(1-a).
\end{align*}
Parameter $\alpha$ is the operational benefit of delegating the first decision, such as a shorter replenishment cycle, and $\gamma$ is the rate of diminishing returns. Misalignment $\delta$ measures losses from AI errors, such as an order for the wrong quantity. Because the firm delegates routine decisions first, the misalignment loss has no linear term. The verification burden $\kappa$ is the verifier capacity that each unit of authority requires, and the cost of one unit of capacity is normalized to one. Plausible-sounding errors are harder to catch, so they increase $\kappa$. The approval cost $\eta$ is the cost of approving a retained decision. All five parameters are positive, and $\alpha>\gamma$, so the operational benefit increases throughout $[0,1]$.

Define
\begin{align}\label{eq:b-A}
b\triangleq\alpha-\kappa+\eta\qquad\text{and}\qquad A\triangleq\gamma+2\delta.
\end{align}
Here $b$ represents the \emph{net benefit of delegation}, the value of the first delegated decision, and $A$ represents the rate at which the marginal value of delegation decreases as authority increases. Up to the constant $-\eta$, the objective becomes $ba-\frac{A}{2}\,a^2$, which is strictly concave, and the optimal authority is
\begin{align}\label{eq:a-single}
a^*=\Pi_{[0,1]}\!\left(\frac{b}{A}\right)=\Pi_{[0,1]}\!\left(\frac{\alpha-\kappa+\eta}{\gamma+2\delta}\right),
\end{align}
where $\Pi_{[0,1]}(x)\triangleq\min\{1,\max\{0,x\}\}$ denotes the projection onto the unit interval. When the task is partly delegated, the marginal return on authority, $\alpha-\gamma a+\eta$, equals its marginal cost, $\kappa+2\delta a$. Authority therefore increases with the operational benefit $\alpha$ and the approval cost $\eta$, and it decreases with the verification burden $\kappa$, the rate of diminishing returns $\gamma$, and misalignment $\delta$. Because the misalignment loss has no linear term, the firm delegates some decisions if and only if $b>0$, whatever the misalignment $\delta$.

Optimal authority depends on the five parameters only through $b$ and $A$. We keep misalignment and the verification burden separate because guardrails act on them differently. Narrower menus of allowed actions lower misalignment $\delta$ but can also reduce the operational benefit, and durable event logs and escalation rules lower the verification burden $\kappa$. When the task is partly delegated, stricter guardrails increase authority if and only if they reduce the marginal cost of authority, $\kappa+2\delta a$, by more than they reduce the marginal operational benefit (\cref{app:proofs} of the Online Appendix).

\subsection{Two-Task Model and Workflow Design}
\label{subsubsec:two-stage}

We now extend the single-task model to two linked tasks. Consider a workflow in which AI drafts a proposal in task~1, such as a replenishment plan or a diagnosis, and commits resources to execute it in task~2, as with a purchase order or a course of treatment. We refer to the decisions in task~1 as \emph{proposals} and to those in task~2 as \emph{commitments}. A delegated proposal reaches task~2 without approval, and a delegated commitment is executed without approval. Let $a_i\in[0,1]$ denote the authority delegated to AI in task $i$. The results of \cref{sec:analysis} hold for any two linked tasks. The firm's expected value is
\begin{align}\label{eq:two-task-value}
V(a_1,a_2)=\sum_{i=1}^{2}\Big(\alpha_i a_i-\frac{\gamma_i}{2}\,a_i^2-\delta_i a_i^2-\kappa_i a_i-\eta_i(1-a_i)\Big)+\phi\,a_1a_2,
\end{align}
where the task parameters are as in the single-task model and $\phi$ measures the interaction between the tasks. The parameters can differ across the two tasks because AI's capability is uneven, even within one workflow, a pattern that \citet[p.~403]{DellAcquaEtAl2026} call a ``jagged technological frontier.''

If $\phi>0$, the tasks are \emph{complementary}: authority in one task increases the marginal return on authority in the other, because handoffs between the tasks are less costly when neither task requires approval. With $\phi<0$, the tasks are \emph{congested}: they draw on the same verifiers, and the marginal cost of verification increases with the verifiers' load, so more authority in one task increases the marginal cost of authority in the other.

With the net benefits $b_i\triangleq\alpha_i-\kappa_i+\eta_i$ and $A_i\triangleq\gamma_i+2\delta_i$ as in \eqref{eq:b-A}, and dropping constants, we rewrite \eqref{eq:two-task-value} as
\begin{align}\label{eq:Vtilde}
\widetilde V(a_1,a_2)=b_1a_1+b_2a_2-\frac{1}{2}\big(A_1a_1^2+A_2a_2^2-2\phi\,a_1a_2\big)=b^\top a-\frac{1}{2}\,a^\top Qa,
\end{align}
where $a=(a_1,a_2)^\top$, $b=(b_1,b_2)^\top$, and
\begin{align*}
Q\triangleq\begin{pmatrix}A_1&-\phi\\-\phi&A_2\end{pmatrix}
\qquad\text{and}\qquad
D\triangleq\det Q=A_1A_2-\phi^2.
\end{align*}
Let $\rho\triangleq\phi/\sqrt{A_1A_2}$ denote the normalized interaction. We maintain $D>0$, equivalently $|\rho|<1$, throughout, so $Q$ is positive definite and $\widetilde V$ is strictly concave with a unique maximizer on $[0,1]^2$. The objective $\widetilde V(a)$ is the value that delegation adds over a workflow in which every decision requires approval.

We model congestion through a shared verification load. Suppose that the same verifiers check delegated work in both tasks and that each unit of delegated authority in task~$i$ requires $\kappa_i>0$ units of their capacity, as in \cref{sec:single-task}. Their \emph{verification load}, the capacity that checking delegated decisions requires, is $L\triangleq\kappa_1a_1+\kappa_2a_2$, and it costs $\frac{c}{2}\,L^2$ with $c>0$. The cost increases faster than the load because service providers speed up at the expense of quality when their workload is heavy \citep{KCTerwiesch2009} or when they fall behind schedule \citep{JinDingShechterArneja2026}. The verifiers may also approve \emph{retained work}, the decisions that require approval. We assume that checking a delegated decision requires more verifier capacity than approving a retained one, because an error in delegated work is found later, often after the decision is executed, when it costs more to correct. For ease of exposition, we let the cost of approving retained work be $\eta_i$, as in \cref{sec:single-task}, so it does not add to the verification load. In \cref{sec:single-task}, the marginal cost of verification is constant; here it increases with the total load, so we remove $\kappa_i$ from the net benefits and write the firm's value as
\begin{align}\label{eq:shared-load}
U(a)=\sum_{i=1}^{2}\Big[(\alpha_i+\eta_i)\,a_i-\frac{A_i}{2}\,a_i^2\Big]-\frac{c}{2}\,(\kappa_1a_1+\kappa_2a_2)^2,
\end{align}
which is the objective \eqref{eq:Vtilde} with $\alpha_i+\eta_i$ in place of the net benefits $b_i$, $A_i+c\kappa_i^2$ in place of $A_i$, interaction $\phi=-c\kappa_1\kappa_2$, and $D=A_1A_2+c\,(A_1\kappa_2^2+A_2\kappa_1^2)>0$. If approving retained work also adds to the verification load, the objective keeps the form \eqref{eq:Vtilde}, and the tasks are congested if and only if delegation moves the verifiers' load in the same direction in both tasks, as our assumption ensures (\cref{app:proofs} of the Online Appendix). Delegation lowers the load in a task if approving a retained decision there requires more verifier capacity than checking a delegated one, as when AI drafts clinical notes (\cref{sec:service}). If delegation adds to the load in the other task, the two tasks are complementary.

\subsection{Benchmark}
\label{sec:benchmark}

As a benchmark, we first consider a workflow in which three conditions hold: (i) the tasks do not interact ($\phi=0$), as when each task has its own verifiers and handoffs are costless; (ii) the firm learns nothing from delegating; and (iii) the verification burden $\kappa_i$ does not change as the operational benefit $\alpha_i$ increases. The firm then sets authority in each task as if it were the only task:
\begin{align*}
a_i^*=\Pi_{[0,1]}\!\left(\frac{b_i}{A_i}\right),\qquad i=1,2.
\end{align*}
In this benchmark, autonomy follows capability task by task. Better AI in a task, with a higher operational benefit $\alpha_i$ or lower misalignment $\delta_i$, never lowers authority in that task and leaves authority in the other task unchanged. A forward-looking firm delegates as much as a myopic firm, whatever improvement in AI it expects. Our results show how these conclusions change when a condition fails: \cref{sec:analysis} relaxes (i), \cref{sec:dynamics} relaxes (ii), alone and together with (i), and \cref{sec:ext-tails} relaxes (iii).

\section{Analysis}
\label{sec:analysis}

In this section, we relax condition~(i) of the benchmark in \cref{sec:benchmark} and analyze how the interaction between the tasks changes the authority the firm grants.

\subsection{Impact of Better AI Systems}

We first examine how better AI in task~1 changes authority in task~2, which the benchmark leaves unchanged. Suppose better AI makes proposals \emph{more valuable}, that is, increases the operational benefit $\alpha_1$ of delegating them, and with it the net benefit $b_1$, without changing the verification burden $\kappa_1$. The firm delegates more proposals, and when the tasks interact ($\phi\neq0$), authority in task~2 can change as well. If the tasks are complementary, delegating commitments becomes more valuable: more proposals reach task~2 without approval, and requiring approval for the commitments built on them forgoes more of that speed. Under congestion, the extra delegated proposals add to the verifiers' load, which increases the marginal cost of delegating commitments. A higher net benefit in one task can therefore increase authority in the other if the tasks are complementary and lower it if they are congested.
\begin{proposition}\label{prop:multiplier}
Suppose the net benefit of one task increases, all else equal. If the tasks are congested ($\phi<0$), authority in the other task does not increase, and it falls whenever both tasks are partly delegated. If the tasks are complementary ($\phi>0$), authority in the other task does not fall, and it increases whenever both tasks are partly delegated.
\end{proposition}
\cref{prop:multiplier} shows that better AI in one task can call for less autonomy in a linked task. Intuitively, under congestion, the firm requires approval for more commitments to offset part of the heavier verification load, and it forgoes part of the net benefit of delegating them. When both tasks are partly delegated, the optimum solves the first-order conditions $Qa=b$, so it equals the unconstrained solution $a^u=Q^{-1}b$, that is,
\begin{align}\label{eq:unconstrained}
a_1^u=\frac{A_2b_1+\phi\,b_2}{D}\qquad\text{and}\qquad a_2^u=\frac{A_1b_2+\phi\,b_1}{D},
\end{align}
so $\partial a_2^u/\partial b_1=\partial a_1^u/\partial b_2=\phi/D$. We call such an allocation \emph{interior}; unless we note otherwise, the comparative statics in the rest of the paper describe interior allocations. Under congestion, a firm whose net benefit in task~1 increases by $\Delta b_1>0$ lowers authority in task~2 by $|\phi|\,\Delta b_1/D$. \cref{fig:regime-map} sets $A_1=1.6$ and $A_2=2.4$, and its panel~(a) sets $\phi=-1$. At those parameters and $b=(0.6,1.2)^\top$, a gain of $0.1$ in $b_1$ lowers the share of task~2 delegated from 46 to 43 percent. Under congestion, authority in task~2 also decreases when better AI lowers misalignment in proposals ($\delta_1$), because $\partial a_2^u/\partial\delta_1=-2\phi\,a_1^u/D$, which is positive whenever $a_1^u>0$.

\cref{prop:multiplier} holds the parameters of task~2 fixed, although better AI in task~1 can make commitments more valuable to delegate. Suppose it increases $b_1$ by $\Delta b_1$ and $b_2$ by $\theta\,\Delta b_1$. Under congestion, authority in task~2 then decreases if and only if this second gain is small ($\theta<|\phi|/A_1$, $0.625$ in the example above), and a gain above the threshold increases it.

Proposals can instead become \emph{more readily verifiable}, that is, have a lower verification burden $\kappa_1$. The next proposition characterizes this case: under the shared verification load, a slightly lighter burden lowers authority in task~2 when the firm delegates few proposals and increases it when the firm delegates many.
\begin{proposition}\label{prop:verification-rebound}
Under the shared verification load \eqref{eq:shared-load}, suppose both tasks are partly delegated. A small reduction in $\kappa_1$, the verification burden in task~1, raises authority in task~1. If $a_1<(\alpha_1+\eta_1)/(2A_1)$, the reduction raises the verification load of task~1, $\kappa_1a_1$, and lowers authority in task~2. If $a_1\ge(\alpha_1+\eta_1)/(2A_1)$, it lowers that load and raises authority in task~2.
\end{proposition}
\cref{prop:verification-rebound} shows that more readily verifiable proposals can leave the verifiers with a heavier load. Intuitively, a lighter verification burden lowers the verifier capacity that each delegated proposal requires, but the firm delegates more proposals. The verification load of task~1, $\kappa_1a_1$, therefore decreases only if delegated proposals increase by a smaller percentage than the burden decreases. When the firm delegates few proposals, even a modest increase in them is a large percentage increase, so the load increases and authority in task~2 decreases. This is the verification rebound. It resembles the backfire case of the rebound effect, in which an efficiency gain increases total energy use \citep{GillinghamRapsonWagner2016}. Because each reduction increases $a_1$, a large reduction that starts below the threshold can carry $a_1$ above it and increase authority in task~2 (\cref{app:proofs} of the Online Appendix).

\subsection{Global Solution and Workflow Regimes}

Having characterized interior allocations, we next examine when a task receives no authority or full authority. For task~2, define
\begin{align*}
S_2^0\triangleq b_2+\phi\,\Pi_{[0,1]}\!\left(\frac{b_1}{A_1}\right)\qquad\text{and}\qquad S_2^1\triangleq b_2-A_2+\phi\,\Pi_{[0,1]}\!\left(\frac{b_1+\phi}{A_1}\right),
\end{align*}
where $S_2^0$ is the marginal value of the first unit of authority in task~2 when task~1's authority is optimal given $a_2=0$, and $S_2^1$ is the marginal value of the last unit when task~1's authority is optimal given $a_2=1$. We define $S_1^0$ and $S_1^1$ symmetrically. These marginal values describe the optimal allocation: the firm requires approval for every decision in a task ($a_i=0$) when even the first unit of authority adds no value, and it delegates the whole task ($a_i=1$) when even the last unit adds value.
\begin{proposition}\label{prop:global-box}
Task $i$ receives no authority if and only if $S_i^0\le0$, and full authority if and only if $S_i^1\ge0$. If $S_i^0>0>S_i^1$ for both tasks, the optimal allocation is $a^u$ in \eqref{eq:unconstrained}.
\end{proposition}
By \cref{prop:global-box}, these marginal values determine the regime of each workflow. In the human-in-the-loop regime, the firm delegates some proposals and requires approval for every commitment ($a_1>0=a_2$), which is optimal when $S_2^0\le0<S_1^0$. In the reverse regime, which we call AI-in-the-loop, it requires approval for every proposal and delegates some commitments ($a_1=0<a_2$), which is optimal when $S_1^0\le0<S_2^0$. In the human-led regime, the firm requires approval for every decision ($a_1=a_2=0$), which is optimal if and only if neither net benefit is positive. Under congestion, delegated proposals lower the value of the first delegated commitment, so the firm may require approval for every commitment even when both net benefits are positive.

\begin{figure}[!t]
\centering
\includegraphics[width=\textwidth]{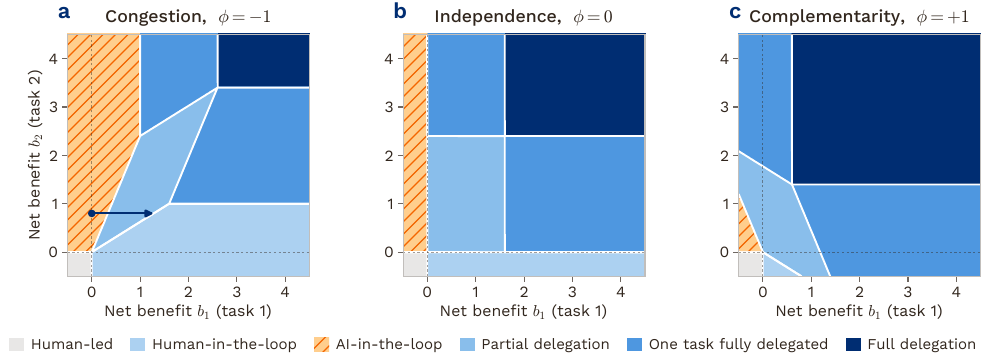}
\caption{Optimal workflow regimes over the net benefits $(b_1,b_2)$. Along the arrow in panel (a), a higher net benefit in task~1 moves the workflow to the human-in-the-loop regime.}
\label{fig:regime-map}
\end{figure}

Relative to independence (panel b of \cref{fig:regime-map}), complementarity enlarges the region of full delegation (panel c), and congestion enlarges the regimes in which the firm delegates only one task (panel a). Along the arrow in panel~(a), where $b_2=0.8$, task~2 on its own would receive authority $1/3$, and it does when $b_1=0$. As $b_1$ increases, the firm delegates more proposals, and their verification load lowers the value of the first delegated commitment. At $b_1=1.28$, this value reaches zero, and the workflow enters the human-in-the-loop regime, in which every commitment requires approval.

\subsection{Interaction and Coordination}

The firm's optimal allocation sets authority in both tasks jointly. We next characterize the reduction in the firm's value when each task has its own manager. Suppose each manager sets authority in one task and is judged on a measure that leaves out the interaction term $\phi\,a_1a_2$. Each manager then chooses $a_i=b_i/A_i$ when that level lies in $(0,1)$, whatever the other chooses, so the authority under separate managers is $a^{\mathrm{mod}}\triangleq(b_1/A_1,\,b_2/A_2)^\top$. A single manager who sets both levels attains the optimal value $V^*(\phi)\triangleq\max_{a\in[0,1]^2}\widetilde V(a)$. The following proposition compares the two arrangements: the optimal value does not decrease as $\phi$ increases, and separate managers can forgo part of it.
\begin{proposition}\label{prop:integration-premium}
The optimal value $V^*$ is nondecreasing in $\phi$ on $\phi^2<A_1A_2$, with $dV^*/d\phi=a_1^*a_2^*$, and $V^*(\phi)=V^*(0)$ whenever $\phi\le0$ and one task has a nonpositive net benefit. If $a^u$ and $a^{\mathrm{mod}}$ lie in $(0,1)^2$, separate managers forgo the coordination premium $\widetilde V(a^u)-\widetilde V(a^{\mathrm{mod}})=\rho^2\,\widetilde V(a^u)$, which is strictly positive whenever $\phi\neq0$.
\end{proposition}
\cref{prop:integration-premium} implies that, at interior allocations, setting authority task by task is costly whenever the tasks interact. If the tasks are congested, each manager grants more authority than the firm would, because each ignores the verification cost that authority in one task imposes on the other: the first-order conditions give $a_i^{\mathrm{mod}}-a_i^u=-\phi\,a_j^u/A_i$. At the parameters of panel~(a) of \cref{fig:regime-map} with $b=(0.6,1.2)^\top$, the manager of task~1 delegates 37.5 percent of its decisions, against the firm's 8.5 percent, and separate managers forgo $26$ percent of the value that the firm's optimal delegation adds. The coordination premium is the share $\rho^2$ of that value, so it is small when the tasks interact weakly, at $9$ percent when $\rho=0.3$. Placing both tasks under one manager, or judging each manager on the whole workflow's value, recovers the premium. Under the shared load \eqref{eq:shared-load}, so does charging each manager $cL^*$ per unit of verifier capacity, where $L^*$ is the firm's optimal load, in place of the cost of the verification load in that manager's task; each manager's first-order condition then matches the firm's. \citet{PekgunGriffinKeskinocak2008} show that a similar instrument, a transfer price combined with bonus payments, coordinates a firm in which marketing sets the price and production sets the lead time.

A higher $\phi$ increases the value of every allocation that delegates both tasks and leaves the value of every other allocation unchanged, so $V^*$ cannot decrease as $\phi$ increases. By the envelope theorem, the marginal value of $\phi$ is $a_1^*a_2^*$, which is positive only when both tasks receive positive authority.

\section{Learning and the Dynamics of Autonomy}
\label{sec:dynamics}

In \cref{sec:ai-decision-rights}, we consider a single period. We now allow the net benefit $b$ to change over time as AI improves and the firm gains experience with delegated work. We write $a^s$ for the static optimum of \cref{sec:ai-decision-rights,sec:analysis} and $a^*$ for the optimal authority of a forward-looking firm.

\subsection{Learning by Delegating}
\label{sec:learning-single}

To begin with, we examine the effect of learning on authority in the single-task model of \cref{sec:single-task} with two periods, the current one and the next. The firm has net benefit $b$ and chooses authority $a\in[0,1]$ in the current period. Its net benefit in the next period is
\begin{align*}
\hat b=b+g+\psi\,a,
\end{align*}
where $g\ge0$ is the gain in the net benefit from outside progress, such as an improved model from the AI vendor, and $\psi$ is the net rate of learning by delegating. The rate combines three effects on next period's $b=\alpha-\kappa+\eta$. Adaptation of AI to the task increases the operational benefit $\alpha$, because each delegated decision leaves a record of where the AI system's instructions need changes. Checking delegated decisions trains the verifiers, and this experience lowers the verification burden $\kappa$. Verifiers who make fewer decisions themselves can also lose the judgment that verification requires, and this atrophy increases $\kappa$. The net rate $\psi$ is positive if adaptation and experience exceed atrophy, and vice versa. We hold the approval cost $\eta$ and $A$ fixed. In \cref{sec:ext-horizon}, experience also lowers misalignment.

\begin{figure}[!t]
\centering
\includegraphics[width=\textwidth]{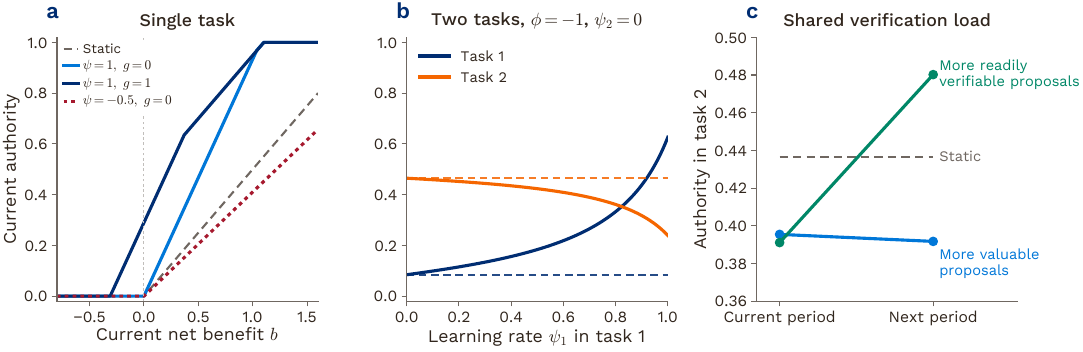}
\caption{Authority under learning by delegating. Dashed lines show the allocation without learning.}
\label{fig:learning}
\end{figure}

In the next period, the firm solves the single-period problem of \cref{sec:single-task} and obtains $J(\hat b)\triangleq\max_{x\in[0,1]}\{\hat b\,x-\frac{A}{2}\,x^2\}$. In the current period, it solves
\begin{align*}
\max_{a\in[0,1]}\ W(a)\triangleq ba-\frac{A}{2}\,a^2+\beta\,J(b+g+\psi\,a),
\end{align*}
where $\beta\in(0,1]$ is the discount factor. By the envelope theorem, the marginal value of next-period net benefit is $\Pi_{[0,1]}(\hat b/A)$, the authority $\hat a$ the firm grants next period. A myopic firm ignores the next period and sets $a^s\triangleq\Pi_{[0,1]}(b/A)$, as in \cref{sec:single-task}. We call $a^*-a^s$ the learning premium. We impose the following condition on the learning rate.
\begin{assumption}\label{ass:moderate-learning}
$\beta\psi^2<A^2$.
\end{assumption}
Delegating more now increases next period's net benefit and therefore next period's authority, which makes each further unit of net benefit more valuable. Learning thus increases the marginal value of current authority at rate $\beta\psi^2/A$. \cref{ass:moderate-learning} keeps that rate below $A$, the rate at which the marginal value of current authority decreases, so $W$ is strictly concave and the optimal authority $a^*$ is unique. We maintain \cref{ass:moderate-learning} from here on. A forward-looking firm delegates at least as much as a myopic firm if adaptation and experience at least offset atrophy, and at most as much otherwise.
\begin{proposition}\label{prop:learning-premium}
The learning premium $a^*-a^s$ is nonnegative if $\psi\ge0$ and nonpositive if $\psi\le0$, and its absolute value is nondecreasing in anticipated progress $g$ and in the discount factor $\beta$; if $\psi\ge0$, it is also nondecreasing in $\psi$. If $a^*$ and $a^s$ lie in $(0,1)$, the premium equals $\beta\psi\,\hat a/A$.
\end{proposition}
When $a^*$ and $a^s$ lie in $(0,1)$, the premium in \cref{prop:learning-premium} is proportional to the authority $\hat a$ that the firm grants next period. Intuitively, each unit of current authority changes next period's net benefit by $\psi$, and each unit of next-period net benefit adds $\hat a$ to next period's value, because the firm gains it on every decision delegated next period. The value of experience from a unit of current authority is therefore $\beta\psi\,\hat a$ in present value, and dividing it by $A$ gives the learning premium. Investments that accelerate learning, such as logging and incident review, increase the marginal value of current authority: if the firm delegates part of the task next period, $\partial^2W/\partial a\,\partial\psi=\beta(\hat a+\psi\,a/A)$, which is positive for $\psi\ge0$. Panel~(a) of \cref{fig:learning} sets $A=2$ and $\beta=0.9$. At $b=0.5$, the myopic firm grants $0.25$, and a forward-looking firm grants $0.47$, $0.70$, and $0.21$ when $(\psi,g)$ equals $(1,0)$, $(1,1)$, and $(-0.5,0)$, respectively.

If the firm delegates part of the task in both periods (interior $a^*$ and $\hat a$),
\begin{align}\label{eq:learning-premium}
a^*=\frac{A\,b+\beta\psi\,(b+g)}{A^2-\beta\psi^2}\qquad\text{and}\qquad\frac{\partial a^*}{\partial g}=\frac{\beta\psi}{A^2-\beta\psi^2},
\end{align}
so if the net learning rate $\psi$ is positive, the firm delegates more now when it expects better AI. The firm can change authority each period at no cost, so delegating now binds it to nothing, and postponing delegation until AI improves would forgo the experience that delegation produces. Anticipated progress can still lower current delegation if experience becomes obsolete, just as expertise specific to one technology is partly lost when a producer moves to a better one \citep{JovanovicNyarko1996}. Suppose a larger improvement in the next model release makes more of the firm's experience obsolete, so that the learning rate $\psi$ decreases as anticipated progress $g$ increases. In this case, anticipated progress lowers current delegation if $\psi$ decreases fast enough (\cref{app:proofs} of the Online Appendix).

When the net benefit is negative ($b<0$), a myopic firm requires approval for every decision. Let $\hat a^0\triangleq\Pi_{[0,1]}\big((b+g)/A\big)$ denote the authority the firm would grant next period without experience. A forward-looking firm still delegates some decisions, which we call a pilot, if the value of experience from the first delegated decision exceeds the current cost of delegating it.
\begin{corollary}\label{cor:pilot}
If $b\le0$, the firm delegates positive authority in the current period if and only if $\beta\psi\,\hat a^0>-b$. In particular, it delegates none if $b+g\le0$ or $\psi\le0$.
\end{corollary}
In \cref{cor:pilot}, the value of experience is $\beta\psi\,\hat a^0$ in present value, and the current cost of delegating that decision is $-b$. Experience is thus an investment: the larger the current cost of delegating, the more authority the firm must expect to grant next period to justify a pilot. The firm in panel~(a) of \cref{fig:learning} with $\psi=g=1$ pilots whenever $b>-0.31$. With more than two periods, the firm's objective can fail to be concave even under \cref{ass:moderate-learning}, which is a two-period condition, and a pilot can be nearly all-or-nothing. With $A=1$, $\beta=0.9$, $\psi=0.6$, and $g=0.04$ in each of three periods, optimal first-period authority jumps from $0$ to about $0.93$ as the current net benefit increases past about $-0.096$, so the test in \cref{cor:pilot} does not determine the choice (\cref{app:proofs} of the Online Appendix).

\subsection{Learning Across Linked Tasks}
\label{sec:learning-tasks}

Having characterized learning in a single task, we next examine whether learning in one task can lower authority in a linked task. As in \cref{sec:learning-single}, each unit of current authority in task $i$ increases that task's next-period net benefit by $\psi_i$, the rate of learning by delegating in task $i$. The rates can differ across tasks, as when the firm learns more from delegated proposals than from delegated commitments, and they are nonnegative unless we say otherwise. Let $a=(a_1,a_2)^\top$ denote current authority in tasks~1 and~2 of \cref{subsubsec:two-stage}. The next-period net benefits are $\hat b=b+g+\Psi a$ with $\Psi\triangleq\operatorname{diag}(\psi_1,\psi_2)$, where $g\in\mathbb{R}^2_+$ is progress outside the firm. Let $J(\hat b)\triangleq\max_{x\in[0,1]^2}\{\hat b^\top x-\frac{1}{2}\,x^\top Qx\}$ denote the next-period value and $\hat a$ its maximizer. In the current period, the firm maximizes $W(a)\triangleq b^\top a-\frac{1}{2}\,a^\top Qa+\beta\,J(b+g+\Psi a)$ over $[0,1]^2$, and the myopic allocation $a^s$ maximizes $\widetilde V$ in \eqref{eq:Vtilde}. \cref{ass:moderate-learning} extends to two tasks as follows.
\begin{assumption}\label{ass:moderate-learning-two}
The matrix $Q-\beta\,\Psi Q^{-1}\Psi$ is positive definite.
\end{assumption}
\cref{ass:moderate-learning-two} requires learning in each task to be small relative to that task's $A_i$ adjusted for the response of authority in the other task (for task~1, $D/A_2=A_1-\phi^2/A_2$). Without learning in task~2 ($\psi_2=0$), it reduces to $\sqrt{\beta}\,|\psi_1|<D/A_2=A_1-\phi^2/A_2$. The assumption again makes $W$ strictly concave, and we maintain it in this subsection.

The learning premium of each task now has two parts. A task's own learning increases its authority, as in \cref{sec:learning-single}. Learning in the other task also changes this task's authority through the interaction $\phi$, increasing it if the tasks are complementary and lowering it if they are congested. If $a^*$ and $a^s$ are interior, the first-order conditions give $Qa^*=b+\beta\,\Psi\hat a$ and $Qa^s=b$. Subtracting gives the premium vector $a^*-a^s=\beta\,Q^{-1}\Psi\hat a$, which applies $Q^{-1}$, the response of authority to net benefits in \eqref{eq:unconstrained}, to the gains in net benefit $\beta\Psi\hat a$. Task by task,
\begin{align}\label{eq:premium-vector}
\begin{aligned}
a_1^*-a_1^s&=\frac{\beta}{D}\big(A_2\,\psi_1\hat a_1+\phi\,\psi_2\hat a_2\big),\\
a_2^*-a_2^s&=\frac{\beta}{D}\big(\phi\,\psi_1\hat a_1+A_1\,\psi_2\hat a_2\big).
\end{aligned}
\end{align}
With nonnegative rates, learning thus does not lower authority in either task when the tasks are complementary, and it can lower authority in one task when they are congested.
\begin{proposition}\label{prop:learning-tasks}
Suppose $a^*$ and $a^s$ lie in $(0,1)^2$. (i) If the tasks are complementary or do not interact ($\phi\ge0$), the forward-looking firm grants at least as much authority as the myopic firm in both tasks. (ii) If the tasks are congested ($\phi<0$), the forward-looking firm grants less authority than the myopic firm in task $j$ if and only if $|\phi|\,\psi_i\hat a_i>A_i\,\psi_j\hat a_j$, where $i$ denotes the other task; this happens in at most one task. (iii) If the tasks are congested and only task~1 has a positive learning rate ($\psi_1>0=\psi_2$, with $\hat a_1>0$), the forward-looking firm grants more authority in task~1 and strictly less in task~2 than the myopic firm.
\end{proposition}
\cref{prop:learning-tasks}~(iii) shows that learning by delegating, akin to better AI in task~1, can call for less autonomy in task~2. To gain experience, the forward-looking firm grants more authority in task~1. Under congestion, that extra authority increases the verification load and, with it, the marginal cost of authority in task~2. The condition in \cref{prop:learning-tasks}~(ii), $|\phi|\,\psi_i\hat a_i>A_i\,\psi_j\hat a_j$, weighs learning in the other task against a task's own learning. Learning in task $i$ increases the marginal cost of authority in task $j$ by an amount proportional to $|\phi|\,\psi_i\hat a_i/A_i$, and learning in task $j$ itself increases the marginal value of authority there by an amount proportional to $\psi_j\hat a_j$, with the same factor. Task $j$ receives less authority than under the myopic firm if the first force is larger. This cannot happen in both tasks, because $\phi^2<A_1A_2$. Even a task with a high learning rate can receive less authority if the firm expects to grant little authority there next period, or if the other task's $A_i$ is low. Panel~(b) of \cref{fig:learning} uses the parameters of panel~(a) of \cref{fig:regime-map} with $b=(0.6,1.2)^\top$, $g=(0.2,0.2)^\top$, and $\beta=0.9$, and only task~1 learns. At $\psi_1=1$, the forward-looking firm grants authority $0.63$ in task~1 and $0.24$ in task~2, against $0.08$ and $0.46$ for a myopic firm. If delegation in task~1 instead erodes more skill than it builds ($\psi_1<0=\psi_2$) and $\hat a_1>0$, \eqref{eq:premium-vector} gives the reverse: less authority in task~1 and, under congestion, more in task~2 than a myopic firm grants.

\subsection{Two Channels of Learning}
\label{sec:two-channels}

\cref{prop:learning-tasks} treats learning as an increase in a task's net benefit, whatever its source. When the same verifiers check both tasks, the source matters. Experience with delegated proposals can improve later proposals in two ways. It can make proposals more valuable, as when AI learns which of its proposals the firm adopts, or more readily verifiable, as when AI learns to flag the items it is uncertain about, so that verifiers need less capacity to find errors.

We return to the shared verification load \eqref{eq:shared-load}. If experience makes proposals more valuable, their next-period operational benefit increases to $\alpha_1+g_1+\psi_\alpha a_1$, with $\psi_\alpha>0$. Experience that makes them more readily verifiable instead lowers the next-period verification burden per unit of authority in task~1 to $\kappa_1-\psi_\kappa a_1$, with $\psi_\kappa\in(0,\kappa_1)$ so that the burden stays positive. We assume the firm learns nothing from delegating in task~2. Learning there would increase current authority in task~2, as in \cref{prop:learning-tasks}, and would work against the decrease in that authority that \cref{prop:two-channels}~(i) establishes. We compare next period's allocation with the one the firm would choose without learning. The forward-looking objective need not be concave here, so the result applies to any interior maximizer $a^*$. The two channels move authority in task~2 in the same direction in the current period and can move it in opposite directions next period.
\begin{proposition}\label{prop:two-channels}
Suppose every allocation we compare is interior. (i) Under either channel, the forward-looking firm now grants more authority in task~1 and less in task~2 than the myopic firm. (ii) If experience makes proposals more valuable, authority in task~2 next period is lower than without learning. (iii) If experience makes proposals more readily verifiable, authority in task~2 next period is higher than without learning if and only if learning lowers the verification load that task~1 generates next period.
\end{proposition}
In the current period, both channels work as in \cref{prop:learning-tasks}: to gain experience, the firm grants more authority in task~1, and the added verification load in task~1 increases the marginal cost of authority in task~2. Next period, the channels differ. More valuable proposals lead the firm to delegate more of them, which lowers authority in task~2, as in \cref{prop:multiplier}. More readily verifiable proposals have two opposite effects on the verification load of task~1, the burden per unit of authority times the authority granted. Each delegated proposal requires less verification, but the firm delegates more proposals, and the load decreases only if the first effect is larger. A small reduction in the verification burden lowers this load if and only if authority in task~1 is at least $(\alpha_1+g_1+\eta_1)/(2A_1)$, as in \cref{prop:verification-rebound}. Learning therefore lowers the load that task~1 generates next period, and increases authority in task~2, whenever next-period authority in task~1 without learning exceeds this threshold and the allocation stays interior as the verification burden decreases (\cref{lem:load-falls} in the Online Appendix). Below the threshold, learning can produce the verification rebound of \cref{prop:verification-rebound}. Panel~(c) of \cref{fig:learning} uses $\alpha_i+\eta_i=1.2$, $A_1=1$, $A_2=1.5$, $\kappa_1=\kappa_2=0.5$, $c=2$, $\beta=0.9$, $g=0$, and $\psi_\alpha=\psi_\kappa=0.3$. There, a myopic firm sets authority in task~2 at $0.436$ in the current period, and a forward-looking firm sets it at $0.395$ if experience makes proposals more valuable and at $0.391$ if it makes them more readily verifiable. Next period, authority in task~2 is $0.392$ in the first case and $0.480$ in the second, against $0.436$ without learning.

\section{Operations Autonomy Levels in Practice}
\label{subsec:OAL}

So far, we have characterized the optimal authority in each task, first without learning (\cref{sec:analysis}) and then with learning by delegating (\cref{sec:dynamics}). In this section, we use these results to place workflows on the Operations Autonomy Levels (OALs) introduced in \cref{sec:intro}. OALs classify a workflow by the authority an AI system holds, the limits on that authority, the path by which exceptions are escalated, and whether a human can intervene in time. They draw on the levels of automation of \citet[Table~8.2]{SheridanVerplank1978}, which include levels at which the computer acts after approval or unless vetoed in time, and on \citet{ParasuramanSheridanWickens2000}, who separate decision and action selection from action implementation. For vehicles, SAE~J3016 defines levels of driving automation, whose level numbers do not correspond to ours \citep{SAEJ3016-2026}. A recent scale ranks AI systems by capability and autonomy \citep{MorrisEtAl2024LevelsAGI}, and \citet{DaiSimchiLeviWuXie2026AssuredAutonomy} describe operational autonomy along six dimensions. An OAL describes one workflow, so the same AI system can sit at different levels in different workflows.

In the model, authority is the pair $(a_1,a_2)$, the shares of proposals and of commitments the firm delegates, and the levels add distinctions of governance that these two shares do not capture, such as how quickly a human can intervene. Limits on authority lower misalignment ($\delta_2$) and the tail term ($\zeta$), which measures the cost of rare, severe errors (\cref{sec:ext-tails}). Escalation and intervention set the verification burden ($\kappa_2$). \cref{tab:oal} sets out the six levels, their controls, their place in the model, and documented deployments. We then apply the levels to software development, supply chain and manufacturing, and service operations, three domains of technology-enabled operations \citep{Swaminathan2025OMForum}.

\begin{table}[!t]
\caption{Operations Autonomy Levels}
\label{tab:oal}
\centering
\renewcommand{\baselinestretch}{1}\footnotesize
\renewcommand{\arraystretch}{1.3}
\setlength{\tabcolsep}{4pt}
\begin{tabularx}{\textwidth}{@{}l >{\raggedright\arraybackslash}X c c >{\raggedright\arraybackslash}p{4.2cm} >{\raggedright\arraybackslash}p{3.1cm}@{}}
\toprule
 & & \multicolumn{2}{c}{Authority} & & \\
\cmidrule(lr){3-4}
Level & Definition & $a_1$ & $a_2$ & Controls added & Documented example \\
\midrule
OAL 0 & \textit{Report.} Reports and data only. & $0$ & $0$ & Time-stamped reports checked against records. & Routine reporting and dashboards \\
OAL 1 & \textit{Advise.} AI proposes; humans approve every commitment. & $(0,1]$ & $0$ & Calibrated confidence levels; a reason for each recommendation; logged approvals. & Fulfillment planning; clinical notes \\
OAL 2 & \textit{Default.} Some commitments execute unless a human overrides them in time. & $[0,1]$ & $(0,1)$ & Quick overrides; tamper-proof change logs. & Retail pricing \\
OAL 3 & \textit{Bounded execute.} AI executes within preset limits. & $[0,1]$ & $(0,1)$ & Hard action constraints; exposure caps; alerts; tested rollback. & Robotaxis; coding agents \\
OAL 4 & \textit{Execute/negotiate.} AI executes and negotiates with outside parties under agreed rules. & $[0,1)$ & $1$ & Compliance checks against the agreed rules; audit trails; tested shutdown. & Supplier negotiations \\
OAL 5 & \textit{Managed domain.} AI runs a whole domain within objectives and limits that the firm sets and reviews. & $1$ & $1$ & Limits that AI cannot change; independent stress tests; human approval of changes to the AI system. & Electricity market bidding \\
\bottomrule
\end{tabularx}
\par\smallskip
\begin{minipage}{\textwidth}\footnotesize\normalbaselines\textit{Notes.} $a_1$ and $a_2$ are the shares of proposals and commitments delegated (\cref{subsubsec:two-stage}). A commitment that is executed unless overridden within a stated window counts as delegated. Controls are cumulative; each row lists only the controls it adds. The documented examples, whose placement on the scale is ours, are as follows. OAL~1: optimization solvers draft fulfillment plans, and planners confirm them and oversee their execution \citep{SimchiLeviMellouMenachePathuri2026}; clinicians review AI-drafted notes \citep{Afshar2025AmbientAIRCT}. OAL~2: Zalando's algorithms set prices by default, and category managers override a small share of them, usually in weekly rounds \citep{HueldenEtAl2024Pricing}. OAL~3: robotaxis drive on their own and ask remote staff for guidance in difficult situations \citep{Pena2026SenateTestimony,Register2023CruiseRemoteHelp}; an OpenAI team's coding agents often merge their own pull requests \citep{OpenAI2026HarnessEngineering}. OAL~4: Walmart has used a chatbot to negotiate prices and payment terms with tail-end suppliers, within trade-offs its buyers set in advance \citep{VanHoekEtAl2022Walmart}. OAL~5: algorithms that follow preset rules, with almost no human involvement, make the great majority of rebids for battery and renewable plants in Australia's National Electricity Market \citep{AER2026AutoBidding}.\end{minipage}
\end{table}

\subsection{Levels and Model Regimes}

OALs grade a workflow mainly by authority over commitments, and the columns $a_1$ and $a_2$ of \cref{tab:oal} place each level in a regime of \cref{fig:regime-map} (\cref{prop:global-box}). Every commitment requires approval at OALs~0 and~1, which is optimal if the first unit of authority over commitments adds no value ($S_2^0\le0$). At OAL~0, AI only reports, or each proposal it drafts requires approval. At OAL~1, the human-in-the-loop regime, some proposals are delegated. Some but not all commitments are delegated at OALs~2 and~3, in which $S_2^0>0>S_2^1$, and only the controls in use separate the two levels. All commitments are delegated at OALs~4 and~5, in which the last unit adds value ($S_2^1\ge0$). A large approval cost $\eta_2$ and small misalignment $\delta_2$ favor this condition. OAL~5, the full-delegation regime, also delegates every proposal, and OAL~4 leaves some proposals with humans. Every proposal can still require approval at OALs~2 through~4 ($a_1=0$), the AI-in-the-loop regime. The optimal level depends on whether the first and the last delegated commitment add value ($S_2^0$ and $S_2^1$), a test that weighs capability against misalignment and the verification burden, so a capable model can belong at OAL~1 and a simple rule at OAL~5. If the tasks are congested, a higher $b_1$ raises neither $S_2^0$ nor $S_2^1$ and lowers them if task~1 is partly delegated given $a_2=0$ and given $a_2=1$, respectively. Better AI in task~1 can therefore move a workflow down the scale, as along the arrow in panel~(a) of \cref{fig:regime-map}.

The controls of OALs~2 and~3 act through the model's parameters. Quick overrides and tamper-proof change logs lower the verification burden of commitments ($\kappa_2$), which increases $S_2^0$ and can move a workflow from OAL~1 to OAL~2. Exposure caps, hard action constraints, and tested rollback lower misalignment ($\delta_2$) and the tail term ($\zeta$). Because the firm delegates its most routine commitments first, on which errors cost almost nothing, these controls leave $S_2^0$ unchanged unless they also lower the operational benefit $\alpha_2$ or raise $\kappa_2$. When authority over commitments is partial, they increase it if they lower the marginal misalignment cost by more than the marginal operational benefit (\cref{sec:single-task}), which marks the move from OAL~2 to OAL~3. By lowering misalignment, they also increase $S_2^1$, which governs the move to OAL~4.

The shared verification load also explains why a firm may keep a capable AI at OAL~1. Under \eqref{eq:shared-load}, the value of the first unit of authority over commitments is $\alpha_2+\eta_2-c\kappa_2L_1$, where $L_1\triangleq\kappa_1a_1$ is the verification load from proposals when no commitment is delegated. More valuable proposals increase this load, so the firm may keep every commitment under approval, and experience with proposals can move the workflow to OAL~2 only if it lowers the load (\cref{app:proofs} of the Online Appendix).

\subsection{Software Development Operations}

Code generation (task~1) and deployment (task~2) are congested ($\phi<0$) if the same human verifiers check both tasks and if finding an error after a change is deployed requires more of their capacity than catching it in review. Holding the deployment task's parameters constant, a code-generation model that writes more valuable code, at the same verification burden, lowers authority over deployment (\cref{prop:multiplier}). In one OpenAI team, coding agents write all the code and often merge their own pull requests after review by other agents, with human review optional, and the team reports that human quality-assurance capacity became its bottleneck as code throughput grew \citep{OpenAI2026HarnessEngineering}. By \cref{prop:two-channels}, learning from delegated code raises next-period authority over deployment only if it makes generated code more readily verifiable and lowers the verification load of the code. Learning that only makes the code more valuable lowers authority over deployment both now, relative to a myopic firm, and next period, relative to the allocation without learning.

\subsection{Supply Chain and Manufacturing Operations}

Suppose one team of supply planners checks AI-generated replenishment plans and the purchase orders based on them. If delegated plans and delegated orders both add to the team's verification load, the tasks are congested, which enlarges the regimes in which the firm delegates only plans or only orders (\cref{prop:global-box}; panel~(a) of \cref{fig:regime-map}). In Microsoft's cloud supply chain, optimization solvers produce fulfillment plans, language models answer planners' questions about them, and planners check that a plan suits the business and oversee its execution \citep{SimchiLeviMellouMenachePathuri2026}. We place this workflow at OAL~1, reading the planners' confirmation as approval of the plan's execution, the commitment. In the model, valuable AI plans, combined with a high verification burden of orders, can keep every order under approval, because the first delegated order then adds no value ($S_2^0\le0$). Quick overrides that lower the verification burden of orders can move the workflow past OAL~1, and exposure caps and tested rollback, which limit misalignment, can raise the share of orders delegated and mark OAL~3. To curb the bullwhip effect, \citet[p.~556]{LeePadmanabhanWhang1997} suggest that one member of a supply chain make ordering decisions for the others. Our model gives a different reason to coordinate planning and ordering, because separate managers who share one team of planners and are each judged on their own task can grant more authority than the firm would (\cref{prop:integration-premium}).

In manufacturing, if sensor data reveal errors in maintenance schedules, maintenance scheduling has a low verification burden, and a maintenance workflow can leave OAL~1. If its objectives can also be stated precisely, misalignment is low, and the firm can delegate a larger share of maintenance decisions.

\subsection{Service Operations}
\label{sec:service}

Service operations pair decisions that allocate capacity, such as routing customer requests, with commitments to customers, such as the prices they are quoted. AI-set prices raise legal concerns \citep{Cohen2026PricingAI}, which add to the cost of a misaligned price. Price floors and ceilings act as the exposure caps of OAL~3 against extreme prices. If a misrouted request can be reassigned at little cost, routing has a low verification burden, and a workflow that routes requests can operate at OAL~2 with override windows. Irreversible commitments with legal or clinical consequences carry high misalignment and tail losses, so the firm delegates a smaller share of them than of reversible commitments with the same net benefit, even when the workflow is above OAL~1.

Ambient documentation, in which AI drafts clinical notes from the conversation between clinician and patient, is now widely used in healthcare, and it can lighten the clerical work of an overloaded clinical workforce \citep{DaiMcDonaldBaumgart2026Lancet}. In the two-task model, a draft note is a proposal: AI writes each draft, and the clinician checks and edits it. The clinician then signs the note as author of record, a commitment the firm does not delegate, so the workflow stays at OAL~1. Randomized trials report modest reductions in documentation time and improvements in measures of burnout \citep{Afshar2025AmbientAIRCT,Lukac2025AmbientScribesRCT}, and in one trial, drafts contained occasional errors that clinicians had to correct \citep{Lukac2025AmbientScribesRCT}. Documentation time fell in the trial of \citet{Afshar2025AmbientAIRCT} and for one of the two products in that of \citet{Lukac2025AmbientScribesRCT}. Motivated by these trials, we consider the case in which checking a delegated draft takes less of the clinicians' capacity than approving a retained draft, so that delegated drafting lowers their workload. If delegating a second task that the same clinicians check adds to their workload, the two tasks are complementary (\cref{app:proofs} of the Online Appendix), so a more valuable drafting tool increases authority in the second task (\cref{prop:multiplier}).

\subsection{Measurement and Testable Predictions}

Approval logs record $a_2$, the share of commitments released without approval. Increases in the operational benefit and the avoided approval cost ($\alpha_i+\eta_i$) appear as shorter cycle times and less time spent on approval. Misalignment $\delta_i$ is measured by how audited losses per delegated action increase with the delegated share, and the verification burden $\kappa_i$ is measured in verifier capacity per delegated unit, logged apart from time spent approving retained work. Under the shared verification load, authority over commitments depends on proposals only through the verification load $L_1=\kappa_1a_1$ that they generate: whenever commitments are partly delegated, their first-order condition gives $a_2=(\alpha_2+\eta_2-c\kappa_2L_1)/(A_2+c\kappa_2^2)$. When delegated work in both tasks adds to the same verifiers' load, a firm whose AI drafts more valuable proposals should grant less authority over commitments, provided the improvement adds little to the gain from delegating commitments (\cref{prop:multiplier}). If the workflow is at OAL~1 with proposals partly delegated, the improvement instead raises the net benefit of delegating commitments required to reach OAL~2. In a single task, expected improvements from future model releases should raise current delegation if learning outpaces erosion and experience transfers to the new models, and should lower it if erosion dominates (\cref{prop:learning-premium}); in a congested workflow, such gains can lower authority in either task (\cref{app:proofs} of the Online Appendix). In a firm that partly delegates both tasks, experience that makes proposals more readily verifiable and lowers their verification load should leave more authority over commitments next period than experience that makes proposals more valuable (\cref{prop:two-channels}).

\section{Extensions}
\label{sec:extensions}

In this section, we extend the model of \cref{sec:ai-decision-rights,sec:dynamics} to longer horizons (\cref{sec:ext-horizon}), many tasks (\cref{sec:ext-ntasks}), a fixed verifier capacity (\cref{sec:ext-sorting}), and rare, severe errors and a verification burden that increases with capability (\cref{sec:ext-tails}).

\subsection{Longer Horizons and Endogenous Misalignment}
\label{sec:ext-horizon}

The analysis of \cref{sec:dynamics} uses two periods. We now examine whether a forward-looking firm still delegates at least as much as a myopic firm over $T\ge2$ periods. Let the state in period $t$ be the pair $(b_t,\delta_t)$ of the net benefit and misalignment. The firm's value in each period is $u(a;b,\delta)\triangleq ba-(\frac{\gamma}{2}+\delta)\,a^2$, where $\gamma>0$ is the rate of diminishing returns, and the state evolves as
\begin{align*}
b_{t+1}=b_t+g_t+\psi\,a_t\qquad\text{and}\qquad \delta_{t+1}=\max\{\underline\delta,\ \delta_t-\psi_\delta\,a_t\},
\end{align*}
where $g_t\ge0$ is the gain in the net benefit from outside progress, $\psi\ge0$ and $\psi_\delta\ge0$ are the rates at which delegation raises the net benefit and lowers misalignment, and $\underline\delta\ge0$ is a floor on misalignment. A forward-looking firm maximizes $\sum_{t=1}^{T}\beta^{t-1}u(a_t;b_t,\delta_t)$ over $a_t\in[0,1]$, with discount factor $\beta\in(0,1]$ and initial misalignment $\delta_1\ge\underline\delta$. In every period, a myopic firm applies the rule of \cref{sec:single-task}, $a^s(b,\delta)\triangleq\Pi_{[0,1]}\big(b/(\gamma+2\delta)\big)$. The following proposition compares the two firms.
\begin{proposition}\label{prop:multiperiod}
If $\psi,\psi_\delta\ge0$, then from the same initial state any optimal policy delegates at least as much authority as the myopic policy in every period along the respective paths.
\end{proposition}
\cref{prop:multiperiod} shows that the comparison in \cref{prop:learning-premium} extends to any finite horizon and to experience that lowers misalignment. Intuitively, because $\psi,\psi_\delta\ge0$, authority granted now cannot lower the net benefit or increase misalignment later, so at any state every optimal policy grants at least $a^s(b,\delta)$. The myopic rule grants weakly more at a higher net benefit and lower misalignment. Starting from the same state, every optimal path therefore grants at least as much authority as the myopic path in each period and enters the next with a net benefit at least as high and misalignment at least as low. The result does not require the firm's objective to be concave, and concavity can fail over longer horizons (\cref{sec:learning-single}).

\subsection{Workflows with \texorpdfstring{$n$}{n} Tasks}
\label{sec:ext-ntasks}

Do the two-task results carry over to workflows with more than two tasks? Let $a\in[0,1]^n$ collect the authority shares of $n$ tasks. The firm maximizes $\widetilde V(a)=b^\top a-\frac{1}{2}\,a^\top Qa$, where $Q\triangleq\Gamma+2\Delta-\Phi$ is positive definite, $\Gamma$ and $\Delta$ are the diagonal matrices of the rates of diminishing returns and of misalignment, and $\Phi$ is the matrix of cross-task interactions. If all interactions are nonnegative, a higher net benefit in any task weakly raises authority in every task. With three or more tasks, a higher net benefit in one task can raise authority in another even if all interactions are negative, by lowering authority in a third. When the same verifiers check every task, as in \eqref{eq:shared-load}, a higher net benefit in one task raises the shared verification load and lowers authority in every other task. If, in addition, only one task has a positive learning rate and receives authority next period, a forward-looking firm grants less authority than a myopic firm in every other task. More than one task can therefore receive less authority than under a myopic firm, unlike in \cref{prop:learning-tasks}. \cref{app:proofs} of the Online Appendix states the conditions and proves these claims.

\subsection{Task Heterogeneity and Optimal Sorting}
\label{sec:ext-sorting}

Which tasks should receive authority when one team of verifiers with fixed capacity checks many similar tasks, such as reorders for different product families? In the base model, verifier capacity has no fixed limit. With such a limit, tasks compete for capacity even if they do not otherwise interact. We index the tasks by $\tau$, distributed according to $F$. Each task has the parameters of \cref{sec:single-task}: operational benefit $\alpha(\tau)$, rate of diminishing returns $\gamma(\tau)$, misalignment $\delta(\tau)$, verification burden $\kappa(\tau)>0$, and a common approval cost $\eta$. The verifiers have $\mathcal K>0$ units of capacity, so authority must satisfy $\int\kappa(\tau)\,a(\tau)\,dF(\tau)\le\mathcal K$. Let $\mu\ge0$ be the shadow price of verifier capacity, which is zero if the capacity limit is slack. At that price, the firm sets each task's authority separately by maximizing $V(a;\tau)-\mu\,\kappa(\tau)\,a$ \citep{Everett1963}, so each unit of verifier capacity costs $1+\mu$. Optimal authority in task $\tau$ is $a^c(\tau)=\Pi_{[0,1]}\big((\alpha(\tau)-(1+\mu)\,\kappa(\tau)+\eta)/(\gamma(\tau)+2\delta(\tau))\big)$. A task therefore receives some authority if and only if its first delegated decision adds more value per unit of verifier capacity than the shadow price: $\Lambda(\tau)\triangleq(\alpha(\tau)-\kappa(\tau)+\eta)/\kappa(\tau)>\mu$. As $\mathcal K$ decreases, $\mu$ weakly increases, and the tasks with the lowest $\Lambda$ are the first to receive no authority (\cref{app:proofs} of the Online Appendix). How much authority a task receives also depends on its diminishing marginal returns, so a task with a lower $\Lambda$ can receive more.

\subsection{Tail Risk and Verification Burden}
\label{sec:ext-tails}

How does optimal authority respond to rare, severe errors and to a verification burden that increases with capability? We add a tail term to the quadratic misalignment loss: $m(a,\delta)=\delta a^2+\zeta a^p$ with $p>2$ and $\zeta>0$, where $\zeta a^p$ is the expected cost of such errors to a risk-neutral firm. Optimal authority in a partly delegated task solves $b-(\gamma+2\delta)\,a-p\,\zeta a^{p-1}=0$ and decreases as $\zeta$ increases. The tail term adds nothing to the marginal loss at $a=0$, so a task still receives some authority if and only if $b>0$. Full delegation, however, requires a net benefit $b\ge A+p\,\zeta$, where $A=\gamma+2\delta$.

The remaining errors of better AI are rarer, and vigilance for rare errors is more difficult to sustain \citep{Bainbridge1983,BastaniCachon2025}, so we let the verification burden $\kappa(\alpha)$ depend on the operational benefit $\alpha$, which better AI raises. When $\kappa'(\alpha)>1$, the verification burden increases faster than the operational benefit, so the net benefit $b=\alpha-\kappa(\alpha)+\eta$ decreases, and optimal authority can decrease as AI improves. If better AI also has lower misalignment $\delta$, authority decreases whenever the heavier verification burden outweighs the higher operational benefit and the lower misalignment: $\kappa'(\alpha)>1+2a^*|\delta'(\alpha)|$. Here $a^*$ is optimal authority, equal to $b/A$ without tail losses (\cref{app:proofs} of the Online Appendix). Under the shared verification load \eqref{eq:shared-load}, a small increase in the verification burden in task~1 lowers authority in task~2 if authority in task~1 exceeds the threshold $(\alpha_1+\eta_1)/(2A_1)$ of \cref{prop:verification-rebound}. The higher operational benefit in task~1 lowers authority in task~2 further (\cref{prop:multiplier}).

\section{Concluding Remarks}
\label{sec:conclu}

One feature that distinguishes AI from earlier information technologies in operations is that it can perform tasks whose rules cannot be specified in advance, so a firm must decide which of its decisions to delegate to AI. In this paper, we study that choice in a model in which human verifiers, whose capacity is scarce, check each delegated decision after it is executed.

We show that better AI in one task can call for less autonomy in a linked task. When the same verifiers check two tasks, such as proposals and the commitments that execute them, more valuable proposals lead the firm to delegate more of them. Checking those proposals raises the verification load and, hence, the marginal cost of delegating commitments. If better proposals add little to the value of delegating commitments, the firm then requires approval for more commitments. If the workload is heavy enough, the firm delegates no commitments, and every commitment is made only after human approval. %

Learning by delegating can also call for less autonomy over commitments. When the same verifiers check both tasks and the firm learns only from delegated proposals, a forward-looking firm can delegate more proposals now and require approval for more commitments than a myopic firm. %
Experience that makes proposals more valuable leaves AI less authority over commitments next period than it would have without that experience. Experience that makes proposals more readily verifiable leaves more authority over commitments if and only if it lowers the verification load of proposals. The load falls whenever the authority over proposals the firm would grant next period without learning exceeds a threshold we derive in \cref{sec:two-channels}. In a single task, a forward-looking firm delegates at least as much as a myopic firm whenever delegation improves AI and trains the verifiers faster than it erodes their skill.

Delegation decisions should weigh how readily AI's output can be verified along with how valuable it is. When the same verifiers check linked tasks, the firm should set autonomy for the whole workflow or charge each manager for verifier capacity at its marginal cost. Left siloed, managers ignore the verification cost that authority in one task imposes on the other and can grant more authority than the firm would. Quick overrides and change logs, which lower the verification burden, can move a workflow up the Operations Autonomy Levels, and exposure caps, which lower the losses from misalignment, can raise AI's authority when commitments are partly delegated. The levels also specify the human involvement that a label such as ``driverless'' omits. A robotaxi that carries no driver still asks remote staff for guidance in difficult situations \citep{Pena2026SenateTestimony,Register2023CruiseRemoteHelp}.

Our model treats the progress of an AI vendor's system and the cost of verifier capacity as exogenous. How a vendor should divide its investment between making its system's decisions more valuable and making them more readily verifiable, and how a firm should invest in verifier capacity as it delegates more, are interesting directions for future research.

\ACKNOWLEDGMENT{The authors are grateful to Christoph Loch for his substantial and insightful feedback on an earlier version of the manuscript.}

\bibliographystyle{informs2014-noperiods}
\bibliography{ai-ref}

\clearpage

\setcounter{page}{1}
\renewcommand{\thepage}{OA\arabic{page}}

\setcounter{equation}{0}
\renewcommand{\theequation}{OA\arabic{equation}}
\renewcommand{\theHequation}{OA.\arabic{equation}}
\setcounter{section}{0}
\renewcommand{\thesection}{OA.\arabic{section}}
\renewcommand{\theHsection}{OA.\arabic{section}}
\setcounter{table}{0}
\renewcommand{\thetable}{OA\arabic{table}}
\renewcommand{\theHtable}{OA.\arabic{table}}
\setcounter{figure}{0}
\renewcommand{\thefigure}{OA\arabic{figure}}
\renewcommand{\theHfigure}{OA.\arabic{figure}}
\setcounter{proposition}{0}
\renewcommand{\theproposition}{OA\arabic{proposition}}
\renewcommand{\theHproposition}{OA.\arabic{proposition}}
\setcounter{lemma}{0}
\renewcommand{\thelemma}{OA\arabic{lemma}}
\renewcommand{\theHlemma}{OA.\arabic{lemma}}

\RRHFirstLine{\it Online Appendix to ``Autonomy Levels of AI in Business Operations''}
\LRHFirstLine{\it Online Appendix to ``Autonomy Levels of AI in Business Operations''}

\begin{center}
\textbf{\normalsize Online Appendix to ``Autonomy Levels of AI in Business Operations''}
\end{center}

\medskip

\noindent \cref{app:notation} summarizes the notation. \cref{app:proofs} proves the propositions and the corollary in the order in which they appear in the text, together with the lemmas they use, and then derives the other analytical claims in the text, including the computation behind the three-period example of \cref{sec:learning-single}.

\section{Notation}
\label{app:notation}

\cref{tab:notation} lists the notation by the section that introduces it.

\begin{table}[tp]
\SingleSpacedXI
\caption{Summary of Notation}
\label{tab:notation}
\centering
\footnotesize
\renewcommand{\arraystretch}{1.12}
\begin{tabularx}{\textwidth}{@{}p{0.17\textwidth}X@{}}
\toprule
Notation & Description \\
\midrule
\multicolumn{2}{@{}l}{\textit{Decisions and values}}\\
$a$; $a_1,\,a_2$ & Authority: the share of a task's decisions that AI makes without human approval; in task~1 (proposals) and task~2 (commitments) \\
$a^*$; $a^s$ & Optimal authority (forward-looking in \cref{sec:dynamics,sec:ext-horizon}); authority chosen by a myopic firm \\
$a^u$; $a^{\mathrm{mod}}$ & Authority when the bounds $0\le a_i\le1$ are ignored; authority chosen by separate managers of the two tasks \\
$\hat a$; $\hat a^0$ & Next-period authority; next-period authority without experience \\
$V$; $\widetilde V$; $V^*$ & Value of delegation; value it adds over approving every decision, \eqref{eq:Vtilde}; its maximum \\
$W$; $J$ & Forward-looking objective; next-period value \\
$\Pi_{[0,1]}$ & Projection onto $[0,1]$, that is, $\min\{1,\max\{0,x\}\}$ \\
\addlinespace
\multicolumn{2}{@{}l}{\textit{One task (\cref{sec:single-task})}}\\
$G,\,m,\,k,\,h$ & Operational benefit, misalignment loss, verification cost, and approval cost \\
$\alpha$ & Operational benefit of delegating the first decision \\
$\gamma$ & Rate at which the operational benefit diminishes as authority grows \\
$\delta$ & Misalignment: how costly AI errors are in delegated decisions \\
$\kappa$ & Verification burden: verifier capacity required per unit of authority \\
$\eta$ & Approval cost: the cost of approving a retained decision \\
$b$; $A$ & Net benefit of the first delegated decision, $\alpha-\kappa+\eta$; rate at which the marginal value of delegation falls, $\gamma+2\delta$ \\
$\lambda$; $\chi$ & Strictness of guardrails; share of the operational benefit that the strictest guardrails remove (\cref{app:proofs}) \\
\addlinespace
\multicolumn{2}{@{}l}{\textit{Linked tasks (\cref{subsubsec:two-stage,sec:analysis})}}\\
$\phi$; $\rho$ & Interaction between the tasks ($\phi>0$: complementary; $\phi<0$: congested); $\rho=\phi/\sqrt{A_1A_2}$ \\
$Q$; $D$ & Matrix of the $A_i$ and interactions; its determinant \\
$\theta$ & Gain in $b_2$ per unit gain in $b_1$ when AI in task~1 improves \\
$S_i^0$; $S_i^1$ & Marginal value of authority in task $i$ at zero and at full delegation \\
$L$; $c$ & Verification load, $\kappa_1a_1+\kappa_2a_2$; coefficient of its cost, $\frac{c}{2}L^2$ \\
$L_1$ & Verification load of task~1, $\kappa_1a_1$ \\
$B_i$; $U$ & Net benefit before verification, $\alpha_i+\eta_i$ (\cref{app:proofs}); firm's value under the shared verification load \\
$e_i$; $d_i$; $H$ & Verifier capacity required to approve a retained decision; $d_i=\kappa_i-e_i$; $H=e_1+e_2$ (\cref{app:proofs}) \\
\addlinespace
\multicolumn{2}{@{}l}{\textit{Learning by delegating (\cref{sec:dynamics})}}\\
$\beta$; $g$ & Discount factor; gain in net benefit from outside progress, such as an improved model from the AI vendor \\
$\psi$; $\psi_i$; $\Psi$ & Net rate of learning by delegating; in task $i$; $\Psi=\operatorname{diag}(\psi_1,\psi_2)$ \\
$\psi_\alpha$; $\psi_\kappa$ & Increase in $\alpha_1$ and reduction in $\kappa_1$ per unit of current authority in task~1 \\
$\hat b$ & Next-period net benefit \\
\addlinespace
\multicolumn{2}{@{}l}{\textit{Extensions (\cref{sec:extensions})}}\\
$T$; $u$ & Horizon; payoff per period \\
$\psi_\delta$; $\underline\delta$ & Rate at which experience lowers misalignment; floor on misalignment \\
$n$; $\Phi$ & Number of tasks; matrix of cross-task interactions \\
$\Gamma$; $\Delta$ & Diagonal matrices of the $\gamma_i$ and of the $\delta_i$ \\
$\tau$; $F$ & Task type; distribution of task types \\
$\mathcal K$; $\mu$ & Verifier capacity available; its shadow price \\
$\Lambda$; $a^c$ & Net benefit of the first delegated decision per unit of verifier capacity; authority when verifier capacity is fixed \\
$\zeta$; $p$ & Scale of tail losses; tail exponent \\
\bottomrule
\end{tabularx}
\end{table}

\section{Proofs of Technical Results}
\label{app:proofs}

\noindent \emph{Proof of \cref{prop:multiplier}.}
A symmetric $2\times2$ matrix with a positive diagonal entry and a positive determinant is positive definite, so $D>0$ gives $Q\succ0$ and
\begin{align*}
Q^{-1}=\frac{1}{D}\begin{pmatrix}A_2&\phi\\\phi&A_1\end{pmatrix}.
\end{align*}
The unconstrained solution $a^u=Q^{-1}b$ is therefore \eqref{eq:unconstrained}. Differentiating with respect to $b_1$ and $b_2$ gives the stated derivatives, whose cross terms have the sign of $\phi$ because $D>0$.

For the optimum on $[0,1]^2$, which is unique because $Q\succ0$, let $\phi>0$. Then $\widetilde V$ is supermodular in $(a_1,a_2)$ on the lattice $[0,1]^2$, because $\partial^2\widetilde V/\partial a_1\partial a_2=\phi>0$, and it has increasing differences in $(a,b_1)$, because $\partial^2\widetilde V/\partial a_1\partial b_1=1$ and $\partial^2\widetilde V/\partial a_2\partial b_1=0$. By the monotonicity theorem of \citet{Topkis1978}, the maximizer is nondecreasing in $b_1$. If $\phi<0$, the substitution $a_2=1-z$ makes the objective supermodular in $(a_1,z)\in[0,1]^2$, because its cross-partial is $-\phi>0$, and the same argument shows that $a_1^*$ and $z^*$ are nondecreasing in $b_1$, so $a_2^*$ is nonincreasing. The effects of $b_2$ follow by symmetry. Finally, if an improvement raises $b_1$ by $\Delta$ and $b_2$ by $\theta\Delta$, then \eqref{eq:unconstrained} gives $\Delta a_2^u=(\phi+A_1\theta)\,\Delta/D$, which is negative under congestion if and only if $\theta<|\phi|/A_1$. For the optimum on $[0,1]^2$, let $\phi<0$, $\Delta>0$, and $\theta\ge|\phi|/A_1$; let $x$ and $y$ be the optima before and after the improvement; and suppose $y_2<x_2$. Because $x_2>0$ and $y_2<1$, the Karush--Kuhn--Tucker (KKT) conditions, stated in the proof of \cref{prop:global-box}, give $\partial_2\widetilde V(x)\ge0$ and $\partial_2\widetilde V(y)+\theta\Delta\le0$, so $|\phi|(y_1-x_1)\ge\theta\Delta+A_2(x_2-y_2)>0$. Hence $y_1>x_1$, so $y_1>0$ and $x_1<1$, and the KKT conditions for task~1 give $A_1(y_1-x_1)\le\Delta+|\phi|(x_2-y_2)$. Multiplying the bound from the conditions for task~2 by $A_1$ and the bound from the conditions for task~1 by $|\phi|$ yields $D\,(x_2-y_2)\le(|\phi|-A_1\theta)\,\Delta\le0$, a contradiction. Commitment authority at the optimum can therefore fall only if $\theta<|\phi|/A_1$. Under the shared verification load \eqref{eq:shared-load}, $A_1+c\kappa_1^2$ takes the place of $A_1$, and $|\phi|=c\kappa_1\kappa_2$, so the threshold is $c\kappa_1\kappa_2/(A_1+c\kappa_1^2)<\kappa_2/\kappa_1$: an improvement in task~1 can lower authority in task~2 only if $\theta$ is below $\kappa_2/\kappa_1$, the ratio of the verification burden in task~2 to that in task~1. \hfill \emph{Q.E.D.}

\medskip
\noindent \emph{Proof of \cref{prop:verification-rebound}.}
For the shared verification load \eqref{eq:shared-load}, let $B_i\triangleq\alpha_i+\eta_i$ denote the benefit of delegating task $i$ before verification costs, and let
\begin{align*}
Q(\kappa)\triangleq\begin{pmatrix}A_1+c\kappa_1^2&c\kappa_1\kappa_2\\c\kappa_1\kappa_2&A_2+c\kappa_2^2\end{pmatrix}\qquad\text{and}\qquad U(a;B,\kappa)=B^\top a-\frac{1}{2}\,a^\top Q(\kappa)\,a.
\end{align*}
Because $\det Q(\kappa)=A_1A_2+c\,(A_1\kappa_2^2+A_2\kappa_1^2)>0$, $U$ is strictly concave in $a$. At an interior maximizer of $U(\cdot\,;B,\kappa)$, the first-order conditions are $B_1-A_1a_1-c\kappa_1L=0$ and $B_2-A_2a_2-c\kappa_2L=0$, where $L=\kappa_1a_1+\kappa_2a_2$ is the verification load. Write $a_1$, $a_2$, and $L$ as functions of $\kappa_1$, with derivatives denoted by primes. Differentiating the first-order conditions gives $A_1a_1'=-c\,(L+\kappa_1L')$ and $A_2a_2'=-c\kappa_2L'$, and substituting into $L'=a_1+\kappa_1a_1'+\kappa_2a_2'$ yields
\begin{align*}
L'\,\Big(1+\frac{c\kappa_1^2}{A_1}+\frac{c\kappa_2^2}{A_2}\Big)=a_1-\frac{c\kappa_1L}{A_1}=\frac{2A_1a_1-B_1}{A_1},
\end{align*}
where the last step uses $c\kappa_1L=B_1-A_1a_1$. Because $A_2a_2'=-c\kappa_2L'$, authority over commitments falls with the verification burden of proposals if and only if $a_1>B_1/(2A_1)$, half of $B_1/A_1$, the authority over proposals the firm would choose if checking imposed no burden and authority had no upper bound. At $a_1=B_1/(2A_1)$, the derivative vanishes, and the interior solution gives $a_2(\kappa_1-h)-a_2(\kappa_1)=c\kappa_2B_1h^2/\big(2\kappa_1\det Q(\kappa_1-h)\big)>0$ for every $h\neq0$, so any small change in $\kappa_1$, a cut included, raises authority over commitments there. In addition, $L+\kappa_1L'=\big[L\,(1+c\kappa_2^2/A_2)+\kappa_1a_1\big]/(1+c\kappa_1^2/A_1+c\kappa_2^2/A_2)>0$, which implies $a_1'<0$. Authority over proposals thus increases as the verification burden falls, so the condition persists along any interior path of lighter verification burdens. The load of task~1, $L_1=\kappa_1a_1$, satisfies $L_1'=L'-\kappa_2a_2'=L'\,(1+c\kappa_2^2/A_2)=a_1(1+\varepsilon)$, where $\varepsilon\triangleq\kappa_1a_1'/a_1$ is the elasticity of authority over proposals with respect to the verification burden, so the load increases with the verification burden if and only if $|\varepsilon|<1$. A large cut that starts below the threshold can raise authority over commitments: with $A=(2,1)$, $B=(1.5,1.5)$, $c=8$, and $\kappa_2=0.5$, both tasks stay partly delegated as $\kappa_1$ falls from $0.4$ to $0.1$, authority over commitments first falls from $0.346$ to $0.339$ at $\kappa_1=0.3$, and it ends at $0.414$. \hfill \emph{Q.E.D.}

\medskip
\noindent \emph{Proof of \cref{prop:global-box}.}
Because $Q\succ0$, $\widetilde V$ is strictly concave, the problem has a unique maximizer, and the KKT conditions are necessary and sufficient. With $\partial_1\widetilde V(a)=b_1-A_1a_1+\phi\,a_2$ and $\partial_2\widetilde V(a)=b_2-A_2a_2+\phi\,a_1$, they require, for each task $i$, that $\partial_i\widetilde V(a)\le0$ if $a_i=0$, that $\partial_i\widetilde V(a)=0$ if $a_i\in(0,1)$, and that $\partial_i\widetilde V(a)\ge0$ if $a_i=1$. Suppose the optimum has $a_2^*=0$. Then $a_1^*$ maximizes $\widetilde V(a_1,0)=b_1a_1-\frac{A_1}{2}\,a_1^2$ on $[0,1]$, so $a_1^*=\Pi_{[0,1]}(b_1/A_1)$, and the KKT condition for task~2 requires $\partial_2\widetilde V(a_1^*,0)=S_2^0\le0$. Conversely, if $S_2^0\le0$, the allocation $\big(\Pi_{[0,1]}(b_1/A_1),\,0\big)$ satisfies the KKT conditions for both tasks, so it is the unique maximizer. Hence $a_2^*=0$ if and only if $S_2^0\le0$. The same argument at $a_2=1$, where $a_1$ maximizes $\widetilde V(a_1,1)$ and equals $\Pi_{[0,1]}\big((b_1+\phi)/A_1\big)$, shows that $a_2^*=1$ if and only if $S_2^1\ge0$, and interchanging the tasks gives the conditions for task~1. If $S_i^0>0>S_i^1$ for both tasks, both components of $a^*$ are interior, so $Qa^*=b$ and $a^*=a^u$. Finally, $(0,0)$ satisfies the KKT conditions if and only if $b_1\le0$ and $b_2\le0$, which is the condition stated in the text for every decision to require approval. \hfill \emph{Q.E.D.}

\medskip
\noindent \emph{Proof of \cref{prop:integration-premium}.}
For each $a\in[0,1]^2$, $\widetilde V$ is affine in $\phi$ with slope $a_1a_2\ge0$. Because $\widetilde V$ is strictly concave, the maximizer $a^*(\phi)$ is unique, and, by the maximum theorem, it is continuous in $\phi$. For $\tilde\phi\neq\phi$, the allocation $a^*(\phi)$ is feasible at $\tilde\phi$ and $a^*(\tilde\phi)$ is feasible at $\phi$, so
\begin{align*}
(\tilde\phi-\phi)\,a_1^*(\phi)\,a_2^*(\phi)\le V^*(\tilde\phi)-V^*(\phi)\le(\tilde\phi-\phi)\,a_1^*(\tilde\phi)\,a_2^*(\tilde\phi).
\end{align*}
For $\tilde\phi>\phi$, the left inequality shows that $V^*$ is nondecreasing. When we divide by $\tilde\phi-\phi$ and let $\tilde\phi\to\phi$, continuity of $a^*$ gives $dV^*/d\phi=a_1^*a_2^*$. Now suppose $\phi\le0$ and $b_1\le0$. Then $\partial_1\widetilde V(0,a_2)=b_1+\phi\,a_2\le0$ for every $a_2\in[0,1]$, and along the edge $a_1=0$, the objective $b_2a_2-\frac{A_2}{2}\,a_2^2$ is maximized at $\Pi_{[0,1]}(b_2/A_2)$. The allocation $\big(0,\Pi_{[0,1]}(b_2/A_2)\big)$ therefore satisfies the KKT conditions, so it is the unique maximizer. Neither this allocation nor its value depends on $\phi$, and it is also optimal at $\phi=0$, so $V^*(\phi)=V^*(0)$. The case with the tasks interchanged is symmetric.

For the coordination premium, at $a^u=Q^{-1}b$, the value under a single manager is
\begin{align*}
\widetilde V(a^u)=b^\top Q^{-1}b-\frac{1}{2}\,b^\top Q^{-1}QQ^{-1}b=\frac{1}{2}\,b^\top Q^{-1}b=\frac{A_2b_1^2+A_1b_2^2+2\phi\,b_1b_2}{2D}.
\end{align*}
At the separate managers' allocation $a^{\mathrm{mod}}=(b_1/A_1,\,b_2/A_2)^\top$,
\begin{align*}
\widetilde V(a^{\mathrm{mod}})=\frac{b_1^2}{A_1}+\frac{b_2^2}{A_2}-\frac{1}{2}\Big(\frac{b_1^2}{A_1}+\frac{b_2^2}{A_2}-\frac{2\phi\,b_1b_2}{A_1A_2}\Big)=\frac{A_2b_1^2+A_1b_2^2+2\phi\,b_1b_2}{2A_1A_2}.
\end{align*}
Subtracting,
\begin{align*}
\widetilde V(a^u)-\widetilde V(a^{\mathrm{mod}})=\frac{A_2b_1^2+A_1b_2^2+2\phi\,b_1b_2}{2}\Big(\frac{1}{D}-\frac{1}{A_1A_2}\Big)=\frac{\phi^2\big(A_2b_1^2+A_1b_2^2+2\phi\,b_1b_2\big)}{2A_1A_2D},
\end{align*}
which equals $\phi^2\,\widetilde V(a^u)/(A_1A_2)=\rho^2\,\widetilde V(a^u)$. Because $a^{\mathrm{mod}}\in(0,1)^2$, both net benefits are positive, so $b\neq0$; because $Q^{-1}$ is positive definite, $\widetilde V(a^u)>0$, and the premium is strictly positive whenever $\phi\neq0$. \hfill \emph{Q.E.D.}

The proofs for \cref{sec:learning-single} use the following properties of the next-period value.
\begin{lemma}\label{lem:value-single}
If $A>0$, then $J(\hat b)=\max_{x\in[0,1]}\{\hat b\,x-\frac{A}{2}\,x^2\}$ is convex and continuously differentiable, and its derivative $\Pi_{[0,1]}(\hat b/A)$ is nondecreasing and Lipschitz continuous with constant $1/A$.
\end{lemma}
\noindent \emph{Proof.}
The objective is strictly concave in $x$, so the maximizer is $\Pi_{[0,1]}(\hat b/A)$, and
\begin{align*}
J(\hat b)=\begin{cases}0&\text{if } \hat b\le0,\\ \hat b^2/(2A)&\text{if } 0<\hat b<A,\\ \hat b-A/2&\text{if } \hat b\ge A.\end{cases}
\end{align*}
Each piece is differentiable, with derivatives $0$, $\hat b/A$, and $1$, which together equal $\Pi_{[0,1]}(\hat b/A)$; the pieces and their derivatives match at $\hat b=0$ and $\hat b=A$. Hence $J$ is continuously differentiable with derivative $\Pi_{[0,1]}(\hat b/A)$. This derivative is nondecreasing, so $J$ is convex, and $|\Pi_{[0,1]}(x/A)-\Pi_{[0,1]}(y/A)|\le|x-y|/A$ gives the Lipschitz bound. \hfill \emph{Q.E.D.}

\medskip
\noindent \emph{Proof of \cref{prop:learning-premium}.}
Let $\hat b(a)\triangleq b+g+\psi\,a$ denote the next-period net benefit as a function of current authority. By \cref{lem:value-single}, $W$ is continuously differentiable on $[0,1]$ with
\begin{align*}
W_a(a)\triangleq\frac{dW}{da}(a)=b-A\,a+\beta\psi\,\Pi_{[0,1]}\!\left(\frac{\hat b(a)}{A}\right).
\end{align*}
For $0\le a<\tilde a\le1$, \cref{lem:value-single} implies that $\Pi_{[0,1]}(\hat b(\tilde a)/A)-\Pi_{[0,1]}(\hat b(a)/A)$ has the sign of $\psi$ and an absolute value of at most $|\psi|(\tilde a-a)/A$, so
\begin{align*}
W_a(\tilde a)-W_a(a)\le-A(\tilde a-a)+\frac{\beta\psi^2}{A}\,(\tilde a-a)=-\frac{A^2-\beta\psi^2}{A}\,(\tilde a-a)<0
\end{align*}
by \cref{ass:moderate-learning}. The derivative of $W$ is therefore strictly decreasing, $W$ is strictly concave, and $W$ has a unique maximizer $a^*$ on $[0,1]$. Strict concavity implies that $a^*=0$ if $W_a(0)\le0$, that $a^*=1$ if $W_a(1)\ge0$, and that $W_a(a^*)=0$ otherwise. With $\hat a=\Pi_{[0,1]}(\hat b(a^*)/A)$, the three cases give, respectively, $(b+\beta\psi\,\hat a)/A\le0$, $(b+\beta\psi\,\hat a)/A\ge1$, and $A\,a^*=b+\beta\psi\,\hat a$ with $a^*\in(0,1)$, so $a^*$ solves $a=\Pi_{[0,1]}\big((b+\beta\psi\,\hat a)/A\big)$. Conversely, any solution of this equation falls in one of the three cases, so it maximizes $W$, and the solution is unique.

To compare $a^*$ with $a^s$, write $W(a)=u(a)+\beta J(\hat b(a))$ with $u(a)\triangleq ba-\frac{A}{2}\,a^2$. The function $u$ is strictly concave with a unique maximizer $a^s$ on $[0,1]$, and $J$ is nondecreasing. If $\psi\ge0$, then $J(\hat b(a))$ is nondecreasing in $a$; for $a<a^s$, $u(a)<u(a^s)$ and $J(\hat b(a))\le J(\hat b(a^s))$, so $W(a)<W(a^s)$, and hence $a^*\ge a^s$. If $\psi\le0$, then $J(\hat b(a))$ is nonincreasing in $a$, and the same argument applied to $a>a^s$ gives $a^*\le a^s$.

If $a^*$ and $\hat a$ lie in $(0,1)$, then $A\,a^*=b+\beta\psi\,\hat a$ and $A\,\hat a=b+g+\psi\,a^*$; substituting the second into the first gives $(A^2-\beta\psi^2)\,a^*=A\,b+\beta\psi\,(b+g)$, which is \eqref{eq:learning-premium}. If $0<a^*<1$, then $A\,a^*=b+\beta\psi\,\hat a$ even if $\hat a$ is at a bound, and if also $0<a^s<1$, then $A\,a^s=b$; subtracting gives $a^*-a^s=\beta\psi\,\hat a/A$.

For the comparative statics, let $\xi$ denote one of the parameters $g$, $\beta$, and $\psi$, and write $W_a(a;\xi)=b-A\,a+\beta\psi\,\Pi_{[0,1]}\big((b+g+\psi\,a)/A\big)$. If $\psi\ge0$, then for each $a\in[0,1]$, $W_a(a;\xi)$ is nondecreasing in $g$ and in $\beta$, because the projection is nondecreasing and $\beta\psi\ge0$, and it is nondecreasing in $\psi$, because both $\psi$ and the projection are nonnegative and nondecreasing in $\psi$ when $a\ge0$. If $\psi\le0$, then $W_a(a;\xi)$ is nonincreasing in $g$ and in $\beta$. Let $\xi_L<\xi_H$ be two values at which \cref{ass:moderate-learning} holds, with optimal authorities $a_L$ and $a_H$.

In the nondecreasing case, suppose $a_H<a_L$. Then $a_L>0$, so $W_a(a_L;\xi_L)\ge0$, and $a_H<1$, so $W_a(a_H;\xi_H)\le0$. Because $W_a(\cdot\,;\xi_H)$ is strictly decreasing,
\begin{align*}
W_a(a_L;\xi_H)<W_a(a_H;\xi_H)\le0\le W_a(a_L;\xi_L)\le W_a(a_L;\xi_H),
\end{align*}
a contradiction, so $a_H\ge a_L$. In the nonincreasing case, $W_a$ is nondecreasing in $-\xi$, and the same argument applied to $-\xi$ gives $a_H\le a_L$. If $a^*$ and $\hat a$ lie in $(0,1)$, the right side of \eqref{eq:learning-premium} and the implied $\hat a=(b+g+\psi\,a^*)/A$ are continuous in $g$ and stay in $(0,1)$ for nearby $g$, where they solve $a=\Pi_{[0,1]}\big((b+\beta\psi\,\hat a)/A\big)$; by uniqueness, they equal the optimal authorities there, and differentiating \eqref{eq:learning-premium} gives $\partial a^*/\partial g=\beta\psi/(A^2-\beta\psi^2)$, which has the sign of $\psi$ by \cref{ass:moderate-learning}. Finally, $a^s=\Pi_{[0,1]}(b/A)$ does not depend on $g$, $\beta$, or $\psi$, so the premium $a^*-a^s$ inherits these monotonicity properties; because its sign is that of $\psi$, its absolute value is nondecreasing in $g$ and in $\beta$, and, for $\psi\ge0$, in $\psi$. \hfill \emph{Q.E.D.}

\medskip
\noindent \emph{Proof of \cref{cor:pilot}.}
If $b\le0$, then $a^s=0$. By strict concavity, $a^*>0$ if and only if $W_a(0)>0$, and $W_a(0)=b+\beta\psi\,\Pi_{[0,1]}\big((b+g)/A\big)=b+\beta\psi\,\hat a^0$. Hence $a^*>0$ if and only if $\beta\psi\,\hat a^0>-b$. If $b+g\le0$, then $\hat a^0=0$ and $W_a(0)=b\le0$; if $\psi\le0$, then $W_a(0)\le b\le0$. In either case, $a^*=0$. \hfill \emph{Q.E.D.}

The proofs for \cref{sec:learning-tasks} use the following two-task analog of \cref{lem:value-single}. The bound in \cref{lem:value-two} on how fast next-period authority responds to the next-period net benefits keeps $W$ concave under \cref{ass:moderate-learning-two}.
\begin{lemma}\label{lem:value-two}
Let $Q$ be positive definite, let $J(\hat b)=\max_{x\in[0,1]^2}\{\hat b^\top x-\frac{1}{2}\,x^\top Qx\}$, and let $x^*(\hat b)$ denote the maximizer. Then $J$ is convex and continuously differentiable with gradient $x^*(\hat b)$, and for all $\hat b$ and $\tilde b$,
\begin{align*}
0\le\big(x^*(\tilde b)-x^*(\hat b)\big)^\top(\tilde b-\hat b)\le(\tilde b-\hat b)^\top Q^{-1}(\tilde b-\hat b).
\end{align*}
\end{lemma}
\noindent \emph{Proof.}
Completing the square gives $\hat b^\top x-\frac{1}{2}\,x^\top Qx=\frac{1}{2}\,\hat b^\top Q^{-1}\hat b-\frac{1}{2}\,(x-Q^{-1}\hat b)^\top Q\,(x-Q^{-1}\hat b)$, so $x^*(\hat b)$ is the projection of $y\triangleq Q^{-1}\hat b$ onto the convex set $[0,1]^2$ in the norm $\|z\|_Q\triangleq(z^\top Qz)^{1/2}$. The projection satisfies the variational inequality $(y-x^*(\hat b))^\top Q\,(z-x^*(\hat b))\le0$ for every $z\in[0,1]^2$. Write $x\triangleq x^*(\hat b)$, $\tilde x\triangleq x^*(\tilde b)$, and $\tilde y\triangleq Q^{-1}\tilde b$. Applying the inequality at $z=\tilde x$ for $y$ and at $z=x$ for $\tilde y$ and adding gives
\begin{align*}
(\tilde x-x)^\top Q\,(\tilde x-x)\le(\tilde x-x)^\top Q\,(\tilde y-y)=(\tilde x-x)^\top(\tilde b-\hat b).
\end{align*}
The left side is nonnegative, which proves the first inequality. By the Cauchy--Schwarz inequality in the $Q$ inner product, the middle term is at most $\|\tilde x-x\|_Q\,\|\tilde y-y\|_Q$, so $\|\tilde x-x\|_Q\le\|\tilde y-y\|_Q$, and therefore $(\tilde x-x)^\top(\tilde b-\hat b)\le\|\tilde y-y\|_Q^2=(\tilde b-\hat b)^\top Q^{-1}(\tilde b-\hat b)$, which proves the second inequality. In particular, $x^*$ is continuous. For each $x$, the objective is affine in $\hat b$, so $J$ is convex, and
\begin{align*}
J(\tilde b)-J(\hat b)-(\tilde b-\hat b)^\top x^*(\hat b)\in\Big[0,\ (\tilde b-\hat b)^\top\big(x^*(\tilde b)-x^*(\hat b)\big)\Big],
\end{align*}
because $x^*(\hat b)$ is feasible at $\tilde b$ and $x^*(\tilde b)$ is feasible at $\hat b$. The upper end is of smaller order than $\|\tilde b-\hat b\|$ by the continuity of $x^*$, so $J$ is differentiable with gradient $x^*(\hat b)$, which is continuous. \hfill \emph{Q.E.D.}

\medskip
\noindent \emph{Proof of \cref{prop:learning-tasks}.}
Let $\hat b(a)\triangleq b+g+\Psi a$. By \cref{lem:value-two}, $W$ is continuously differentiable with gradient $b-Qa+\beta\,\Psi x^*(\hat b(a))$. For distinct $a,\tilde a\in[0,1]^2$, $\hat b(\tilde a)-\hat b(a)=\Psi(\tilde a-a)$, and \cref{lem:value-two} gives
\begin{align*}
\big(\nabla W(\tilde a)-\nabla W(a)\big)^\top(\tilde a-a)
&=-(\tilde a-a)^\top Q\,(\tilde a-a)+\beta\,\big(x^*(\hat b(\tilde a))-x^*(\hat b(a))\big)^\top\big(\hat b(\tilde a)-\hat b(a)\big)\\
&\le-(\tilde a-a)^\top\big(Q-\beta\,\Psi Q^{-1}\Psi\big)(\tilde a-a)<0
\end{align*}
by \cref{ass:moderate-learning-two}. Hence $W$ is strictly concave and has a unique maximizer $a^*$ on $[0,1]^2$. When $\psi_2=0$, the matrix in \cref{ass:moderate-learning-two} has diagonal entries $A_1-\beta\psi_1^2A_2/D$ and $A_2$, and determinant $(D^2-\beta\psi_1^2A_2^2)/D$, so the assumption holds if and only if $\sqrt\beta\,|\psi_1|<D/A_2$. If $a^*\in(0,1)^2$, then $\nabla W(a^*)=0$, that is, $Qa^*=b+\beta\,\Psi\hat a$ with $\hat a=x^*(\hat b(a^*))$. If $a^s\in(0,1)^2$, then $Qa^s=b$. Subtracting and multiplying by $Q^{-1}$ gives \eqref{eq:premium-vector}. If $\phi\ge0$, every entry of $Q^{-1}$ is nonnegative and $\Psi\hat a\ge0$ componentwise, so $a^*\ge a^s$ componentwise. Now let $\phi<0$. By \eqref{eq:premium-vector}, the premium of task $j$ is negative if and only if $|\phi|\,\psi_i\hat a_i>A_i\,\psi_j\hat a_j$, where $i$ is the other task. The two premiums cannot both be negative: the two inequalities would require $\psi_1\hat a_1>0$ and $\psi_2\hat a_2>0$, and multiplying the two inequalities would give $\phi^2>A_1A_2$, which contradicts $D>0$. Finally, if $\psi_1>0=\psi_2$, then $a_1^*-a_1^s=\beta A_2\psi_1\hat a_1/D$ and $a_2^*-a_2^s=\beta\phi\,\psi_1\hat a_1/D$, which are positive and negative, respectively, when $\hat a_1>0$. If instead delegating proposals erodes skill ($\psi_1<0=\psi_2$) and $\hat a_1>0$, the same expressions give $a_1^*<a_1^s$ and, under congestion, $a_2^*>a_2^s$; the argument for strict concavity above holds for learning rates of either sign. \hfill \emph{Q.E.D.}

The proof of \cref{prop:two-channels} uses the following envelope property. With $U$ as defined in the proof of \cref{prop:verification-rebound}, let $J(B,\kappa)\triangleq\max_{x\in[0,1]^2}U(x;B,\kappa)$, with maximizer $x^*(B,\kappa)$ and verification load $L^*\triangleq\kappa_1x_1^*+\kappa_2x_2^*$.
\begin{lemma}\label{lem:envelope-load}
The value $J$ is differentiable in $B_1$ and in $\kappa_1$, with $\partial J/\partial B_1=x_1^*$ and $\partial J/\partial\kappa_1=-c\,L^*x_1^*$.
\end{lemma}
\noindent \emph{Proof.}
The maximizer is unique by strict concavity and continuous in $(B,\kappa)$ by the maximum theorem. Fix $B$ and let $\tilde\kappa$ differ from $\kappa$ only in its first entry. Feasibility of $x^*(B,\kappa)$ at $\tilde\kappa$ and of $x^*(B,\tilde\kappa)$ at $\kappa$ gives
\begin{align*}
U(x^*(B,\kappa);B,\tilde\kappa)-U(x^*(B,\kappa);B,\kappa)&\le J(B,\tilde\kappa)-J(B,\kappa)\\
&\le U(x^*(B,\tilde\kappa);B,\tilde\kappa)-U(x^*(B,\tilde\kappa);B,\kappa).
\end{align*}
By the mean value theorem, each bound equals $(\tilde\kappa_1-\kappa_1)$ times $\partial U/\partial\kappa_1=-c\,(\kappa_1x_1+\kappa_2x_2)\,x_1$ evaluated at an intermediate verification burden and at the maximizer that appears in that bound. When we divide by $\tilde\kappa_1-\kappa_1$ and let $\tilde\kappa_1\to\kappa_1$, continuity gives $\partial J/\partial\kappa_1=-c\,L^*x_1^*$. The argument for $B_1$ is the same, with $\partial U/\partial B_1=x_1$. \hfill \emph{Q.E.D.}

\medskip
\noindent \emph{Proof of \cref{prop:two-channels}.}
The current-period objective is $W(a)=U(a;B,\kappa)+\beta\,J(\hat B,\hat\kappa)$, where $\hat B_1=B_1+g_1+\psi_\alpha a_1$ and $\hat\kappa=\kappa$ if experience makes proposals more valuable, and $\hat B_1=B_1+g_1$ and $\hat\kappa_1=\kappa_1-\psi_\kappa a_1$ if it makes them more readily verifiable, with $\hat B_2=B_2+g_2$ and $\hat\kappa_2=\kappa_2$ in both cases. By \cref{lem:envelope-load}, $W$ is differentiable. Although $W$ need not be concave, at any interior maximizer $a^*$, the first-order conditions are $Q(\kappa)\,a^*=B+\beta\,(v,0)^\top$, in which $v$, the marginal value of learning from delegated proposals, is $\psi_\alpha\hat a_1$ if experience makes proposals more valuable and $\psi_\kappa c\,\hat L\,\hat a_1$ if it makes them more readily verifiable, where $\hat a=x^*(\hat B,\hat\kappa)$ and $\hat L$ is the next-period verification load. The interior myopic allocation satisfies $Q(\kappa)\,a^s=B$. Hence
\begin{align*}
a^*-a^s=\beta\,Q(\kappa)^{-1}\begin{pmatrix}v\\0\end{pmatrix}=\frac{\beta\,v}{\det Q(\kappa)}\begin{pmatrix}A_2+c\kappa_2^2\\-c\kappa_1\kappa_2\end{pmatrix},
\end{align*}
and because $v>0$ when $\hat a_1>0$, the forward-looking firm grants more authority over proposals and less authority over commitments in the current period in either case.

The next-period allocation is interior, so the first-order condition for commitments gives
\begin{align*}
\hat a_2=\frac{\hat B_2-c\kappa_2\,\hat L_1}{A_2+c\kappa_2^2},\qquad\text{where}\qquad \hat L_1\triangleq\hat\kappa_1\hat a_1
\end{align*}
is the verification load that proposals generate. If experience makes proposals more valuable, $\hat\kappa=\kappa$, and the interior solution $\hat a=Q(\kappa)^{-1}\hat B$ changes with learning by $Q(\kappa)^{-1}(\psi_\alpha a_1^*,0)^\top$, which lowers $\hat a_2$ by $c\kappa_1\kappa_2\psi_\alpha a_1^*/\det Q(\kappa)>0$. If it makes them more readily verifiable, $\hat B$ is the same with and without learning, so $\hat a_2$ is higher with learning if and only if $\hat L_1$ is lower, and \cref{lem:load-falls} gives a sufficient condition for $\hat L_1$ to be lower. \hfill \emph{Q.E.D.}

\begin{lemma}\label{lem:load-falls}
Suppose experience makes proposals more readily verifiable. Fix the next-period net benefits $\hat B$ and suppose the next-period allocation is interior for every verification burden $\tilde\kappa_1\in[\kappa_1-\psi_\kappa a_1^*,\ \kappa_1]$ of proposals. If, without learning, next-period authority over proposals exceeds $\hat B_1/(2A_1)$, then proposals generate a smaller verification load with learning than without it.
\end{lemma}
\noindent \emph{Proof.}
Along the interior path, write $a_1$, $a_2$, and $L=\tilde\kappa_1a_1+\kappa_2a_2$ as functions of $\tilde\kappa_1$, with derivatives denoted by primes. The first-order conditions $\hat B_1-A_1a_1-c\tilde\kappa_1L=0$ and $\hat B_2-A_2a_2-c\kappa_2L=0$ give $A_1a_1'=-c\,(L+\tilde\kappa_1L')$ and $A_2a_2'=-c\kappa_2L'$. Substituting into $L'=a_1+\tilde\kappa_1a_1'+\kappa_2a_2'$ yields
\begin{align*}
L'\,\Big(1+\frac{c\tilde\kappa_1^2}{A_1}+\frac{c\kappa_2^2}{A_2}\Big)=a_1-\frac{c\tilde\kappa_1L}{A_1}=\frac{2A_1a_1-\hat B_1}{A_1},
\end{align*}
where the last step uses $c\tilde\kappa_1L=\hat B_1-A_1a_1$. The load of task~1, $L_1=\tilde\kappa_1a_1$, satisfies $L_1'=L'-\kappa_2a_2'=L'\,(1+c\kappa_2^2/A_2)$, so $L_1'$ has the sign of $2A_1a_1-\hat B_1$. At a fixed shadow value $cL$ of verifier capacity, $a_1=(\hat B_1-c\tilde\kappa_1L)/A_1$ and $d(\tilde\kappa_1a_1)/d\tilde\kappa_1=(2A_1a_1-\hat B_1)/A_1$, so letting $L$ adjust multiplies this derivative by $(1+c\kappa_2^2/A_2)/(1+c\tilde\kappa_1^2/A_1+c\kappa_2^2/A_2)\in(0,1)$. In addition, $\tilde\kappa_1\ge\kappa_1-\psi_\kappa a_1^*>0$ on the interval, so $L+\tilde\kappa_1L'=\big[L\,(1+c\kappa_2^2/A_2)+\tilde\kappa_1a_1\big]/(1+c\tilde\kappa_1^2/A_1+c\kappa_2^2/A_2)>0$, which implies $a_1'<0$: authority over proposals falls as the verification burden increases. Because $L_1'=a_1(1+\varepsilon)$, where $\varepsilon\triangleq\tilde\kappa_1a_1'/a_1<0$ is the elasticity of authority over proposals with respect to the verification burden, the load of task~1 increases with the verification burden if and only if $|\varepsilon|<1$, that is, when $a_1>\hat B_1/(2A_1)$. Hence, if $a_1>\hat B_1/(2A_1)$ at $\tilde\kappa_1=\kappa_1$, then $a_1>\hat B_1/(2A_1)$ for every $\tilde\kappa_1\in[\kappa_1-\psi_\kappa a_1^*,\ \kappa_1]$, so $L_1'>0$ on this interval, and the load at $\kappa_1-\psi_\kappa a_1^*$ is lower than at $\kappa_1$. \hfill \emph{Q.E.D.}

\medskip
\noindent \emph{Proof of \cref{prop:multiperiod}.}
Let $V_{T+1}\equiv0$ and
\begin{align*}
V_t(b,\delta)\triangleq\max_{a\in[0,1]}\big\{u(a;b,\delta)+\beta V_{t+1}\big(b+g_t+\psi\,a,\ \max\{\underline\delta,\delta-\psi_\delta\,a\}\big)\big\}.
\end{align*}
By backward induction and the maximum theorem, each $V_t$ is continuous, so maxima exist. Also by backward induction, each $V_t$ is nondecreasing in $b$ and nonincreasing in $\delta$: $u$ has these properties because $a\ge0$; the transition is nondecreasing in $b$ and in $\delta$; and maximization preserves monotonicity. Consequently, the continuation term $V_{t+1}(b+g_t+\psi\,a,\ \max\{\underline\delta,\delta-\psi_\delta\,a\})$ is nondecreasing in $a$ whenever $\psi,\psi_\delta\ge0$. Because $u(\cdot\,;b,\delta)$ is strictly concave with a unique maximizer $a^s(b,\delta)$ on $[0,1]$, the argument in the proof of \cref{prop:learning-premium} shows that every maximizer in period $t$ is at least $a^s(b,\delta)$ at the same state.

Let $(b_t^*,\delta_t^*)$ and $(b_t^s,\delta_t^s)$ denote the states along an optimal path and the myopic path, respectively. Suppose $b_t^*\ge b_t^s$ and $\delta_t^*\le\delta_t^s$, which hold at $t=1$. Because $a^s(b,\delta)$ is nondecreasing in $b$ and nonincreasing in $\delta$, the optimal authority satisfies $a_t^*\ge a^s(b_t^*,\delta_t^*)\ge a^s(b_t^s,\delta_t^s)=a_t^s$. Then $b_{t+1}^*=b_t^*+g_t+\psi\,a_t^*\ge b_{t+1}^s$ and $\delta_{t+1}^*\le\delta_{t+1}^s$, and induction completes the proof. \hfill \emph{Q.E.D.}

\medskip
\noindent The rest of this section derives the other analytical claims in the text, in the order in which they appear.

\medskip
\noindent \emph{Derivation of the guardrail conditions in \cref{sec:single-task}.}
Let $\lambda\in[0,1]$ measure how strict the guardrails are, and let $\alpha(\lambda)$, $\delta(\lambda)$, and $\kappa(\lambda)$ be differentiable. Stricter guardrails lower misalignment $\delta(\lambda)$ and can move the verification burden $\kappa(\lambda)$ either way. We assume the operational benefit $\alpha(\lambda)$ is nonincreasing: stricter guardrails narrow the actions open to AI and leave it fewer ways to improve operations. Write interior authority as $a^*(\lambda)=N(\lambda)/M(\lambda)$, with $N(\lambda)=\alpha(\lambda)-\kappa(\lambda)+\eta$ and $M(\lambda)=\gamma+2\delta(\lambda)>0$. Then
\begin{align*}
\frac{\partial a^*}{\partial\lambda}=\frac{N'(\lambda)-a^*(\lambda)\,M'(\lambda)}{M(\lambda)}=\frac{\alpha'(\lambda)-\kappa'(\lambda)-2\delta'(\lambda)\,a^*(\lambda)}{M(\lambda)},
\end{align*}
which is positive if and only if $-\kappa'(\lambda)-2\delta'(\lambda)\,a^*(\lambda)>-\alpha'(\lambda)$. In the linear case $\delta(\lambda)=(1-\lambda)\,\delta_0$, $\kappa(\lambda)=(1-\lambda)\,\kappa_0$, and $\alpha(\lambda)=\alpha_0(1-\chi\lambda)$, with $\chi\in[0,1)$ and $\lambda\in[0,1)$, in which strict guardrails may bring $\alpha(\lambda)$ below $\gamma$, we have $\alpha'=-\alpha_0\chi$, $\kappa'=-\kappa_0$, and $\delta'=-\delta_0$, so the condition becomes $\kappa_0+2\delta_0\,a^*(\lambda)>\chi\,\alpha_0$, and \eqref{eq:a-single} gives interior authority
\begin{align*}
a^*(\lambda)=\frac{\alpha_0(1-\chi\lambda)-(1-\lambda)\,\kappa_0+\eta}{\gamma+2(1-\lambda)\,\delta_0}.
\end{align*}
 Because $N$ and $M$ are then linear in $\lambda$, the expression $N'(\lambda)\,M(\lambda)-N(\lambda)\,M'(\lambda)$ has derivative $N''M-NM''=0$, so it does not depend on $\lambda$. It equals $M(\lambda)\big[\kappa_0-\alpha_0\chi+2\delta_0\,a^*(\lambda)\big]$, which has the sign of $\partial a^*/\partial\lambda$, and evaluating it at $\lambda=0$ gives $(\kappa_0-\alpha_0\chi)(\gamma+2\delta_0)+2\delta_0(\alpha_0-\kappa_0+\eta)=\gamma\kappa_0+2\delta_0(\alpha_0+\eta)-\alpha_0\chi\,(\gamma+2\delta_0)$, so the condition is equivalent to
\begin{align*}
\gamma\kappa_0+2\delta_0(\alpha_0+\eta)>\alpha_0\chi\,(\gamma+2\delta_0).
\end{align*}
 \hfill \emph{Q.E.D.}

\medskip
\noindent \emph{Approval of retained work by the shared verifiers (\cref{subsubsec:two-stage}).}
In this extension, approving retained work takes the shared verifiers' capacity, so its cost enters $\frac{c}{2}L^2$, and $\eta_i$ is any remaining cost of a retained decision. Suppose approving one retained unit of task $i$ takes $e_i\ge0$ units of the same verifiers' capacity, so that the load is $L=\sum_i\big[\kappa_ia_i+e_i(1-a_i)\big]=H+d_1a_1+d_2a_2$, where $d_i\triangleq\kappa_i-e_i$ is the net verifier capacity of a delegated unit and $H\triangleq e_1+e_2$; the load \eqref{eq:shared-load} is the case $e_1=e_2=0$. Expanding $\frac{c}{2}L^2$ shows that, up to the constant $-\frac{c}{2}H^2$, the firm's value has the form \eqref{eq:Vtilde} with net benefits $B_i-cHd_i$, $A_i+cd_i^2$ in place of $A_i$, and interaction $\phi=-c\,d_1d_2$, and $\det Q=A_1A_2+c\,(A_1d_2^2+A_2d_1^2)>0$. The tasks are therefore congested if delegation moves the verification load in the same direction in both tasks ($d_1d_2>0$) and complementary if the directions are opposite. At any optimum with interior authority over commitments, the first-order condition for commitments gives
\begin{align*}
a_2=\frac{B_2-c\,d_2\,(H+d_1a_1)}{A_2+c\,d_2^2},
\end{align*}
where $H+d_1a_1=e_2+\kappa_1a_1+e_1(1-a_1)$, so authority over commitments depends on task~1 only through the verifier capacity that proposals take. Now let delegation save verifier capacity in both tasks ($e_i>\kappa_i$), and let $a$ and $\tilde a$ be interior optima at proposal verification burdens $\kappa_1$ and $\tilde\kappa_1<\kappa_1$, with loads $L>0$ and $\tilde L$, and net verifier capacities $\tilde d_1<d_1<0$. The first-order conditions $B_i-A_ia_i-cd_iL=0$ give $A_2(\tilde a_2-a_2)=c\,|d_2|\,(\tilde L-L)$ and $A_1(\tilde a_1-a_1)=c\,(|\tilde d_1|\tilde L-|d_1|L)$. If $\tilde a_2\ge a_2$, then $\tilde L\ge L$, so $\tilde a_1\ge a_1$, and $\tilde L-L=\tilde d_1(\tilde a_1-a_1)+(\tilde d_1-d_1)\,a_1+d_2(\tilde a_2-a_2)<0$, a contradiction. Hence $\tilde a_2<a_2$. A lighter verification burden on proposals lowers the load and, with it, authority over commitments, because each delegated commitment relieves the verifiers by $|d_2|$, and that relief is less valuable when the load is lighter. If experience makes proposals more readily verifiable, as in \cref{prop:two-channels}, next-period authority over commitments is then lower with learning than without it whenever both next-period allocations are interior. \hfill \emph{Q.E.D.}

\medskip
\noindent \emph{Obsolescence and the cross-partial in $\psi$ (\cref{sec:learning-single}).}
By the argument in the proof of \cref{prop:learning-premium}, near an interior configuration, the interior solution \eqref{eq:learning-premium} can be written as $a^*=N/M$ with $N=A\,b+\beta\psi\,(b+g)$ and $M=A^2-\beta\psi^2$. Let $\psi$ depend on $g$. Then $dN/dg=\beta\psi+\beta\psi'(g)\,(b+g)$ and $dM/dg=-2\beta\psi\,\psi'(g)$, so
\begin{align*}
\frac{\partial a^*}{\partial g}=\frac{\beta\psi+\beta\psi'(g)\,(b+g)+2\beta\psi\,\psi'(g)\,a^*}{A^2-\beta\psi^2}=\frac{\beta\big[\psi+\psi'(g)\,(b+g+2\psi\,a^*)\big]}{A^2-\beta\psi^2},
\end{align*}
and because $b+g+\psi\,a^*=A\,\hat a$, the bracket equals $\psi+\psi'(g)\,(A\,\hat a+\psi\,a^*)$. With $\psi>0>\psi'(g)$, anticipated progress therefore lowers current delegation if and only if $|\psi'(g)|>\psi/(A\,\hat a+\psi\,a^*)$, a threshold that falls as $a^*$ and $\hat a$ increase. For the cross-partial, $\partial W_a/\partial\psi=\beta\,\Pi_{[0,1]}(\hat b(a)/A)+\beta\psi\,a/A$ whenever $0<\hat b(a)<A$, which is $\beta(\hat a+\psi\,a/A)$, where $\hat a$ denotes the next-period authority that $a$ induces. For $\psi\ge0$, the proof of \cref{prop:learning-premium} shows that $W_a$ is nondecreasing in $\psi$ at every $a\in[0,1]$, including the points where $\hat b(a)\in\{0,A\}$, at which $\partial W_a/\partial\psi$ may not exist, so $W$ has increasing differences in $(a,\psi)$. \hfill \emph{Q.E.D.}

\medskip
\noindent \emph{Computation for the three-period example.} The three-period example in \cref{sec:learning-single} has $A=1$, $\beta=0.9$, $\psi=0.6$, and $g=0.04$ in each period. For a first-period net benefit of $-0.05$, we solve it by backward induction, maximizing over a grid of $2{,}001$ authority levels in each period. The first-period objective equals $0.0004$ at $a=0$ (where its slope is about $-0.028$) and $-0.0005$ at $a=0.05$, and it is maximized at $a=0.976$, where it equals $0.123$; it is not concave, although $\beta\psi^2=0.324<A^2$. The optimal path is $(0.976,1,1)$. With full authority in both later periods, the first-order condition gives $a=-0.05+\beta\psi\,(1+\beta)=122/125$, so the grid finds the exact first-period choice. With the other parameters fixed, optimal first-period authority jumps from $0$ to about $0.93$ as the first-period net benefit increases past about $-0.096$.

\medskip
\noindent \emph{Anticipated progress across linked tasks.}
At interior allocations, which persist for nearby $g$ because $a^*$ and $\hat a$ are continuous in $g$ ($W$ is strongly concave under \cref{ass:moderate-learning-two}, and $x^*$ is continuous by \cref{lem:value-two}), $Qa^*=b+\beta\,\Psi\hat a$ and $Q\hat a=b+g+\Psi a^*$ give $(Q-\beta\,\Psi Q^{-1}\Psi)\,a^*=b+\beta\,\Psi Q^{-1}(b+g)$. Hence $\partial a^*/\partial g=\beta\,(Q-\beta\,\Psi Q^{-1}\Psi)^{-1}\Psi Q^{-1}$, and if only task~1 learns ($\psi_1>0=\psi_2$), then
\begin{align*}
\frac{\partial a^*}{\partial g_1}=\frac{\beta\psi_1A_2}{D\,\det(Q-\beta\,\Psi Q^{-1}\Psi)}\begin{pmatrix}A_2\\\phi\end{pmatrix}\qquad\text{and}\qquad\frac{\partial a^*}{\partial g_2}=\frac{\beta\psi_1\phi}{D\,\det(Q-\beta\,\Psi Q^{-1}\Psi)}\begin{pmatrix}A_2\\\phi\end{pmatrix},
\end{align*}
and the determinant is positive by \cref{ass:moderate-learning-two}. Under congestion, anticipated progress in proposals raises current authority over proposals and lowers current authority over commitments, and progress in commitments does the reverse, whatever $A_1$ and $A_2$. If progress raises both net benefits equally, $g=g_0\,(1,1)^\top$, the two effects add up to $\beta\psi_1(A_2+\phi)\,(A_2,\phi)^\top/\big(D\det(Q-\beta\,\Psi Q^{-1}\Psi)\big)$, so progress raises authority over proposals and lowers authority over commitments when $|\phi|<A_2$, which holds whenever $A_1\le A_2$, and it lowers authority over proposals and raises authority over commitments when $|\phi|>A_2$. \hfill \emph{Q.E.D.}

\medskip
\noindent \emph{Commitments at OAL~1 under a shared verification load (\cref{subsec:OAL}).}
The objective $U$ defined in the proof of \cref{prop:verification-rebound} has the form \eqref{eq:Vtilde} with net benefits $B_i$, $A_i+c\kappa_i^2$ in place of $A_i$, and interaction $\phi=-c\kappa_1\kappa_2$, so, by \cref{prop:global-box}, commitments receive no authority if and only if
\begin{align*}
S_2^0=B_2-c\kappa_1\kappa_2\,\Pi_{[0,1]}\!\left(\frac{B_1}{A_1+c\kappa_1^2}\right)=B_2-c\kappa_2L_1\le0,
\end{align*}
where $L_1\triangleq\kappa_1\Pi_{[0,1]}\big(B_1/(A_1+c\kappa_1^2)\big)$ is the verification load that proposals generate when commitments receive no authority. Learning from delegated proposals leaves the next-period net benefit of delegating commitments unchanged, so it can move commitments off $a_2=0$ only if it lowers $L_1$. If experience makes proposals more valuable, $L_1$ is nondecreasing in $B_1$, so learning never lowers $L_1$. If it makes them more readily verifiable, $L_1=\kappa_1B_1/(A_1+c\kappa_1^2)$ when authority over proposals is interior, so a reduction in the verification burden from $\kappa_1$ to $\tilde\kappa_1\in(0,\kappa_1)$, with authority over proposals interior at both, lowers the load by $B_1(\kappa_1-\tilde\kappa_1)(A_1-c\kappa_1\tilde\kappa_1)/\big[(A_1+c\kappa_1^2)(A_1+c\tilde\kappa_1^2)\big]$, which is positive if and only if $c\kappa_1\tilde\kappa_1<A_1$. Every reduction therefore lowers the load when $A_1\ge c\kappa_1^2$, which at $a_2=0$ is equivalent to $a_1\ge B_1/(2A_1)$, the threshold of \cref{lem:load-falls}. When $A_1<c\kappa_1^2$, small reductions raise the load, and only reductions to $\tilde\kappa_1<A_1/(c\kappa_1)$ lower it. \hfill \emph{Q.E.D.}

\medskip
\noindent \emph{Claims in \cref{sec:ext-ntasks}.}
Here $\Gamma$ and $\Delta$ are the diagonal matrices of the $\gamma_i$ and the $\delta_i$, $\Phi$ is the symmetric matrix of cross-task interactions with a zero diagonal, and $b\triangleq\alpha-\kappa+\eta$. Because $Q\succ0$, $\widetilde V$ is strictly concave with a unique maximizer on $[0,1]^n$, and the KKT conditions are necessary and sufficient. If we ignore the bounds on authority, the maximizer is $a^u=Q^{-1}b$, with $\partial a^u/\partial b=Q^{-1}$. Suppose $\Phi_{ij}\ge0$ for all $i\neq j$, and write $Q=R^{1/2}(I-P)R^{1/2}$, where $R$ is the diagonal part of $Q$ and $P$ is symmetric with nonnegative entries. Because $Q\succ0$, every eigenvalue of $P$ is below one, and, by the Perron--Frobenius theorem, the spectral radius of $P$ is its largest eigenvalue, so $(I-P)^{-1}=\sum_{k\ge0}P^k$ has nonnegative entries, and so does $Q^{-1}=R^{-1/2}(I-P)^{-1}R^{-1/2}$. For the constrained optimum, $\widetilde V$ is supermodular on $[0,1]^n$ and has increasing differences in $(a,b)$, so the maximizer is nondecreasing in $b$ \citep{Topkis1978}. Negative interactions can produce a positive spillover: with three tasks, $A_i=1$, $\Phi_{12}=\Phi_{13}=-0.5$, and $\Phi_{23}=-0.05$, the matrix $Q$ is positive definite with $\det Q=0.5225$, and $\partial a_2^u/\partial b_3=(Q^{-1})_{23}=0.2/0.5225>0$, because a gain in task~3 lowers authority in task~1 by enough to relieve task~2. Under a shared verification load, the net benefits are $\alpha_i+\eta_i$ and $Q=\operatorname{diag}(A_1,\dots,A_n)+c\,\kappa\kappa^\top$ with $c>0$ and $\kappa_i>0$, and the Sherman--Morrison formula gives
\begin{align*}
Q^{-1}=\operatorname{diag}\Big(\frac{1}{A_1},\dots,\frac{1}{A_n}\Big)-\frac{c\,ww^\top}{1+c\sum_{k}\kappa_k^2/A_k},\qquad w_i\triangleq\frac{\kappa_i}{A_i},
\end{align*}
whose off-diagonal entries are negative, so a higher net benefit in one task lowers authority in every other task whenever every task is partly delegated, and the load $\kappa^\top a^u$ increases, because $\kappa^\top Q^{-1}=\big(w_1,\dots,w_n\big)/\big(1+c\sum_k\kappa_k^2/A_k\big)$ has positive entries. For learning, let each task's experience raise only its own net benefit, at nonnegative rates collected in the diagonal matrix $\Psi$. \cref{lem:value-two} and its proof hold on $[0,1]^n$, and the argument in the proof of \cref{prop:learning-tasks} shows that $W$ is strictly concave when $Q-\beta\,\Psi Q^{-1}\Psi\succ0$ and that interior allocations satisfy $a^*-a^s=\beta\,Q^{-1}\Psi\hat a$. Under a shared verification load with $\psi_1>0=\psi_2=\dots=\psi_n$ and $\hat a_1>0$, every entry of this vector except the first is negative, so the forward-looking firm grants less authority than the myopic firm in $n-1$ tasks. \hfill \emph{Q.E.D.}

\medskip
\noindent \emph{Claims in \cref{sec:ext-sorting}.}
Assume $\alpha$, $\gamma$, $\delta$, and $\kappa$ are measurable and $F$-integrable, with $\gamma+2\delta>0$, and consider measurable allocations. For $\mu\ge0$, let $a^c(\tau;\mu)$ maximize $V(a;\tau)-\mu\,\kappa(\tau)\,a$ over $[0,1]$, which gives the expression in the text, and let $\mathcal L(\mu)\triangleq\int\kappa(\tau)\,a^c(\tau;\mu)\,dF(\tau)$. Each $a^c(\tau;\mu)$ is continuous and nonincreasing in $\mu$ and vanishes once $\mu\ge\Lambda(\tau)$, so, by dominated convergence, $\mathcal L$ is continuous and nonincreasing and tends to zero. If $\mathcal L(0)\le\mathcal K$, set $\mu=0$; otherwise, choose $\mu>0$ with $\mathcal L(\mu)=\mathcal K$. For any feasible allocation $a(\cdot)$,
\begin{align*}
\int V(a(\tau);\tau)\,dF(\tau)&\le\int\big[V(a(\tau);\tau)-\mu\,\kappa(\tau)\,a(\tau)\big]\,dF(\tau)+\mu\,\mathcal K\\
&\le\int\big[V(a^c(\tau;\mu);\tau)-\mu\,\kappa(\tau)\,a^c(\tau;\mu)\big]\,dF(\tau)+\mu\,\mathcal K\\
&=\int V(a^c(\tau;\mu);\tau)\,dF(\tau),
\end{align*}
where the equality uses $\mu\,\mathcal L(\mu)=\mu\,\mathcal K$, so $a^c(\cdot\,;\mu)$ is optimal. Under the quadratic specification, $a^c(\tau;\mu)>0$ if and only if $\alpha(\tau)-\kappa(\tau)(1+\mu)+\eta>0$, that is, $\Lambda(\tau)>\mu$. Because $\mathcal L$ is nonincreasing, a smaller budget requires a weakly larger $\mu$, and a larger $\mu$ removes authority first from the tasks with the lowest $\Lambda$. \hfill \emph{Q.E.D.}

\medskip
\noindent \emph{Claims in \cref{sec:ext-tails}.}
With $A=\gamma+2\delta$, the objective is $ba-\frac{A}{2}\,a^2-\zeta a^p$ up to a constant, with second derivative $-A-p(p-1)\,\zeta a^{p-2}<0$, so it is strictly concave on $[0,1]$. Its derivative is $b$ at $a=0$ and $b-A-p\,\zeta$ at $a=1$, so the optimum is positive if and only if $b>0$ and equals one if and only if $b\ge A+p\,\zeta$. At an interior optimum, the implicit function theorem applies because $A+p(p-1)\,\zeta\,(a^*)^{p-2}>0$, and implicit differentiation of $b-A\,a-p\,\zeta a^{p-1}=0$ gives $\partial a^*/\partial\zeta=-p\,(a^*)^{p-1}/\big[A+p(p-1)\,\zeta\,(a^*)^{p-2}\big]<0$. For the verification burden, $db/d\alpha=1-\kappa'(\alpha)$. Holding $\zeta$ and $p$ fixed, with $A=\gamma+2\delta(\alpha)$, implicit differentiation at an interior optimum gives
\begin{align*}
\frac{\partial a^*}{\partial\alpha}=\frac{1-\kappa'(\alpha)-2a^*\delta'(\alpha)}{A+p(p-1)\,\zeta\,(a^*)^{p-2}},
\end{align*}
whose denominator is positive. If $\delta$ does not depend on $\alpha$, authority falls if and only if $\kappa'(\alpha)>1$. If $\delta'(\alpha)\le0$, it falls if and only if $\kappa'(\alpha)>1+2a^*|\delta'(\alpha)|$, which is $1+2b\,|\delta'(\alpha)|/A$ when $\zeta=0$, because interior authority is then $b/A$. \hfill \emph{Q.E.D.}

\end{document}